\def\ARXIVBUILD{1}
\ifdefined\ARXIVBUILD
  \documentclass{article}
  \usepackage{arxiv}
\else
  \documentclass[review,authoryear]{elsarticle}
  \journal{Computational Statistics and Data Analysis}
\fi

\usepackage[utf8]{inputenc}
\usepackage[T1]{fontenc}
\usepackage{amsmath,amssymb,amsfonts}
\usepackage{booktabs}
\usepackage{longtable}
\usepackage{array}
\usepackage{tabularx}
\usepackage{makecell}
\usepackage{calc}
\usepackage{graphicx}
\usepackage{float}
\usepackage{algorithm}
\usepackage{algpseudocode}
\usepackage{microtype}

\ifdefined\ARXIVBUILD
\else
  \usepackage{hyperref}
\fi

\ifdefined\ARXIVBUILD
  \usepackage{nicefrac}
  \usepackage{doi}
  \usepackage{natbib}
  \usepackage{fancyvrb}
  \usepackage{hyperref}
  \usepackage{url}

  \DefineVerbatimEnvironment{CodeInput}{Verbatim}{fontshape=sl}

  \providecommand{\email}[1]{\href{mailto:#1}{\nolinkurl{#1}}}
\fi

\providecommand{\pkg}[1]{\texttt{#1}}
\providecommand{\code}[1]{{\ttfamily\hyphenchar\font=-1\detokenize{#1}}}

\graphicspath{{./}}

\newcommand{\manuscriptabstract}{%
Analysts examining an unfamiliar, regularly sampled time series must distinguish supported deterministic structure from stochastic persistence and diffuse noise before selecting or interpreting a decomposition or forecasting model. Applying decomposition methods without prior screening risks extracting visually plausible but spurious trends or missing multi-scale periodicities.

We present \pkg{tseda}, a reproducible methodology and open-source Python package (with interactive UI and Notebook interfaces) for exploratory time-series assessment and decomposition. Integrating Singular Spectrum Analysis (SSA) with inferential persistence diagnostics and PELT change-point screening, \pkg{tseda} evaluates signal organization across full-history and active-regime scopes to guide auditable \code{proceed}, \code{stop}, and \code{qualify} decisions. When structure is supported, it decomposes the series into trend, periodic, and noise components, supports interactive visual inspection and window adjustment, detects change points within extracted components, and enables direct comparison against STL and MSTL.

Across 25,500 synthetic series and a 10-series real-world benchmark, \pkg{tseda} achieves 94.30\% recall (91.9\% illustrative application-mix precision) on deterministic structure, halts premature decomposition on persistent series, and agrees with all declared benchmark process references and recovers all 6 documented periods within 15\%, establishing controlled empirical operating boundaries for pre-modelling exploration.
}

\title{Exploratory Assessment of Time Series: A Reproducible Methodology for Evaluating Signal Structure}

\ifdefined\ARXIVBUILD
  \author{Rajiv Sambasivan$^{1,*}$\thanks{$^{1}$r2-ds.com, corresponding author}}
  \renewcommand{\shorttitle}{Exploratory Assessment of Time Series}
  \renewcommand{\headeright}{A Preprint}
  \renewcommand{\undertitle}{A Preprint}
  \hypersetup{
    pdftitle={Exploratory Assessment of Time Series: A Reproducible Methodology for Evaluating Signal Structure},
    pdfauthor={Rajiv Sambasivan},
    pdfkeywords={exploratory analysis, time-series assessment, singular spectrum analysis, change-point detection, reproducibility}
  }
\else
  \author[a]{Rajiv Sambasivan\corref{cor1}}
  \ead{rajiv.sambasivan@r2-ds.com}
  \cortext[cor1]{Corresponding author}
  \address[a]{r2-ds.com}
\fi

\begin{document}

\ifdefined\ARXIVBUILD
  \maketitle
  \begin{abstract}
  \manuscriptabstract
  \end{abstract}
\else
  \begin{frontmatter}
  \begin{abstract}
  \manuscriptabstract
  \end{abstract}
  \end{frontmatter}
\fi

\section{Introduction}\label{introduction}

A practitioner or researcher receiving an unfamiliar, regularly sampled time
series must determine whether apparent smoothness or repetition is supported
before selecting a decomposition or forecasting model. Smooth low-frequency
patterns can arise from stochastic persistence, finite samples can produce
unstable-looking cycles, and diffuse noise can obscure meaningful variation.
Established procedures address these aspects separately, but a systematic way
is needed to combine their evidence and route further analysis.

\pkg{tseda} is a reproducible exploratory assessment methodology and open-source
implementation for regularly sampled time series. It combines SSA with
established persistence, spectral, residual, periodicity, and scope diagnostics
to distinguish diffuse noise and stochastic persistence from supported
structure, assign \code{proceed}, \code{stop}, or \code{qualify} actions, and
record the evidence used for subsequent modelling or interpretation.

\begin{figure}
\centering
\includegraphics[width=\textwidth,height=\textheight,keepaspectratio,alt={Motivating proceed and stop comparison.}]{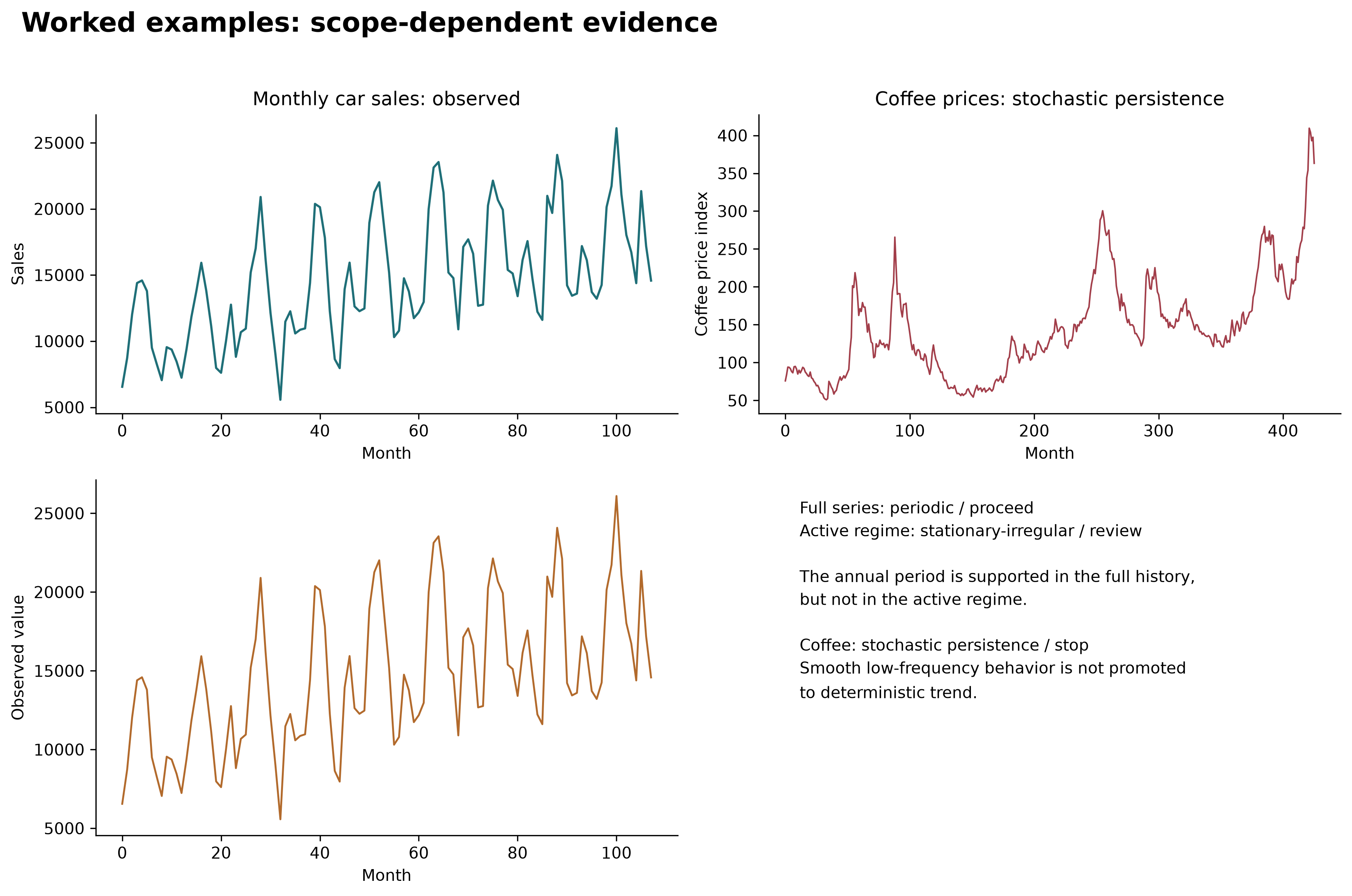}
\caption{Motivating proceed and stop comparison: (a) monthly car sales (full series), (b) coffee prices (full series), and (c) monthly car sales (active regime).}
\label{fig:motivating-comparison}
\end{figure}

Monthly car sales in Figure~\ref{fig:motivating-comparison} illustrate supported structure, whereas coffee prices illustrate
why stochastic persistence stops deterministic decomposition. The worked examples
are discussed in Section~\ref{worked-examples}.

We distinguish \textbf{deterministic structure}, a trend or repeating pattern
supported strongly enough to separate it from random fluctuation;
\textbf{stochastic persistence}, sustained level dependence that can produce
low-frequency shapes resembling trend; and \textbf{diffuse noise}, variation
without a supported trend or repeating component.

An operational workflow may reassess the same evolving signal at successive
planning intervals. We call a contiguous interval a \textbf{regime} (Section~\ref{regimes-and-analytical-scope}). \pkg{tseda} records both full-history evidence and evidence
from an active scope, with full-history results addressing retrospective
questions and active-scope results addressing recent behaviour. Periodicity
is a recurring interval in observations; seasonality is the domain
interpretation of that recurrence.

\subsection{Contribution}\label{contribution}

The contribution of this work is methodological rather than the development of a
new statistical estimator or inferential test. We present a systematic and
reproducible approach to exploratory assessment of regularly sampled time series,
integrating established statistical procedures and the mathematical properties of
Singular Spectrum Analysis into an evidence-based process for evaluating signal
structure. The methodology addresses the analytical decisions that precede
decomposition and modelling: whether apparent structure is supported, which forms
of variation warrant further examination, and whether the available evidence
justifies proceeding with interpretation. The accompanying open-source
implementation makes this process operational, traceable, and repeatable.

The need arises across operational roles. A process analyst in manufacturing or
chemical processing may monitor a signal at a recurring planning cadence. A
site reliability engineer may track application performance or machine-learning
errors over time. A supply-chain analyst may monitor material prices and usage.
In each setting, the signal may change, stochastic variation may be present,
and the analyst may be unfamiliar with both the domain and time-series
preprocessing. Supported deterministic behaviour can have direct operational or
business implications.

\pkg{tseda} operationalizes this need through an integrated exploratory
assessment process. It evaluates spectral organization and persistence,
assesses structural and periodic evidence, reviews residual and scope behaviour,
and records the resulting analytical action. These procedures make previously
implicit choices explicit and configurable while preserving expert judgment and
the distinction between process evidence and component meaning.

The paper makes three contributions:

\textbf{Integrated exploratory assessment methodology.} \pkg{tseda} first
assesses whether a series is diffuse noise, stochastic persistence, or supported
deterministic structure. Noise and persistence routes stop decomposition, while
supported deterministic structure proceeds to component extraction and
periodicity assessment, noise and residual characterization, change-point
analysis in extracted components, direct comparison of the SSA decomposition
with STL/MSTL for validation, and manual window or grouping overrides within
an ordered, evidence-based process.

\textbf{Reproducible and auditable software implementation.} The implementation
records the scope, settings, diagnostics, route, and analytical action so that
an assessment can be reviewed and repeated.

\textbf{Simulation and real-world evaluation of operating characteristics.}
The evaluation reports process-routing and downstream evidence under declared
settings and benchmarks, supporting application-specific calibration.

\pkg{tseda} addresses this pre-modelling need by using the spectral characterization of SSA described in the research literature
\citep{golyandina2001ssa, golyandina2010parameters} to establish the context
needed for subsequent structural characterization. The SSA, STL, and MSTL
comparisons reported in this paper concern explained variance under documented
configurations: STL \citep{cleveland1990stl} and MSTL \citep{bandara2025mstl}
receive supplied seasonal periods, whereas SSA is
assessed through the \pkg{tseda} process. The comparison evaluates reconstruction
agreement under explicitly different configuration requirements: STL and MSTL
remain established options after an analyst has supplied or accepted their
required structure.

Table~\ref{tab:claims-boundaries} summarizes the resulting claims and boundaries.

\begin{table}[htbp]
\centering
\footnotesize
\setlength{\tabcolsep}{3pt}
\caption{Claims and boundaries of the exploratory assessment methodology.}
\label{tab:claims-boundaries}
\begin{tabular}{>{\raggedright\arraybackslash}p{0.21\linewidth}>{\raggedright\arraybackslash}p{0.21\linewidth}>{\raggedright\arraybackslash}p{0.23\linewidth}>{\raggedright\arraybackslash}p{0.23\linewidth}}
\toprule
\pkg{tseda} claim & Operating boundary & Analyst judgment & Evidence that may change the decision \\
\midrule
Initial process route and subsequent analytical action & Operates within declared process classes and settings & Choose the analytical scope and domain context & Initial routing, persistence, periodic, residual, and scope evidence \\
Traceable record of process evidence and structural-characterization settings & Describes evidence for a specific run rather than a calibrated route probability & Review weak or conflicting diagnostics & New observations or external corroboration \\
Conditional decomposition and residual diagnostics & Establishes reconstruction and screening evidence within declared configurations & Interpret components semantically & Sensitivity analysis and domain validation \\
Configurable heuristic thresholds for local calibration & Uses application-specific operating choices & Tune thresholds to application needs & Sensitivity results and domain-specific validation \\
\bottomrule
\end{tabular}
\end{table}

\section{Statistical framework and
workflow}\label{statistical-framework-and-workflow}

The methodology is an integrated assessment process. It proceeds through six
linked stages:

\begin{enumerate}
\item receive and validate a regularly sampled input series;
\item establish the SSA representation and selected analysis window;
\item assess the signal for diffuse noise, stochastic persistence, or organized structure and determine whether the evidence supports proceeding;
\item if proceeding is supported, extract and examine trend, periodic, and noise components and their mathematical and empirical properties;
\item for periodic components, estimate periods and verify cycle support; for components outside the signal pool, characterize them as noise and profile residual behaviour;
\item if proceeding is supported, identify change points in the extracted trend, periodic, and noise components, compare the decomposition against STL and MSTL for validation, permit manual overrides of the SSA window length and grouping, and report the accumulated evidence and interpretation.
\end{enumerate}

Process assessment produces the initial process route. The route is one
analytical result, while \code{proceed}, \code{stop}, and \code{qualify} are
subsequent analytical actions. Initial routing evidence and, where relevant,
component, periodicity, residual, and scope evidence inform the action; these
actions do not retroactively change the initial route. The route and action are
connected parts of one assessment process, not independent methodological
layers.
The \hyperref[algorithm-and-diagnostic-glossary]{algorithm and diagnostic glossary}
defines unfamiliar terms.

\subsection{SSA decomposition}\label{ssa-decomposition}

Let \(y=(y_1,\ldots,y_N)\) denote the observations in the selected
analytical scope. Singular spectrum analysis (SSA) represents the series
using overlapping segments of length \(L\), where \(1 < L < N\). The resulting
patterns are ranked by how much variance they carry.

The ordered pattern strengths form the \textbf{eigenspectrum}. Their
concentration and decay help assess whether the selected series appears
organized or diffuse. They also change after first differencing, which is
useful when screening for stochastic persistence.

SSA is central to the methodology because its mathematical representation
makes spectral concentration, eigentriples, reconstructed components, and the
organization of variation available for assessment. It therefore has two linked
uses. It first supplies a spectrum for process assessment. After that assessment
permits decomposition, it can divide the spectrum into trend, periodic, or
residual components and reconstruct those components. Established inferential
procedures, including ADF and KPSS, provide complementary evidence about
persistence and stationarity. The methodology combines these complementary forms
of evidence into an ordered assessment while retaining the limitations of the
available observations.
\subsubsection{Window selection and trajectory
construction}\label{window-selection-and-trajectory-construction}

For a series of length \(N\), SSA constructs and decomposes a trajectory
matrix with window length \(L\). The principal computation is an eigenvalue
or singular-value decomposition. With a full decomposition, this work scales approximately as \(O(NL^2)\); increasing \(L\) therefore increases runtime
and also reduces \(K=N-L+1\), the number of lagged segments available for
component estimation. The objective of window selection is consequently not to
choose the largest admissible window. It is to select a practical window that
retains enough aggregate variance to represent important variation sequences
without making the analysis unnecessarily costly.

The cadence-based rule supplies an initial SSA window, which is then subject to
a bounded refinement check based on the trailing-eigenvalue share. For
\(\lambda_1\geq\cdots\geq\lambda_L\), the smallest retained eigenvalue has share

\[
\rho_L=\frac{\lambda_L}{\sum_{j=1}^{L}\lambda_j}.
\]

The implementation doubles the window while \(\rho_L\geq\tau\) and
\(2L\leq N/2\), where \(N\) is the series length; it stops otherwise. It does not
reduce an initial window. The default threshold is \(\tau = 0.10\). Since
\(\lambda_L\) is the smallest retained eigenvalue,
\(\rho_L\leq 1/L\). Thus, for \(L>10\), the stopping condition is mathematically
guaranteed at the default threshold regardless of the spectral shape. At
\(L=10\), equality is possible only if all retained eigenvalues are equal.
For smaller windows, the check can still distinguish some spectral
configurations. The empirical behavior of this threshold is examined in
Section~\ref{threshold-sensitivity-analysis}.

The window rule is a bounded starting choice, not an optimal or fully adaptive
spectral method. It can help at small window lengths, but it becomes less useful
as the window grows. The allowed range is \(2\leq L\leq N/2\). If the
cadence-based starting window falls outside this range, \pkg{tseda} reports an
error rather than reducing it. It may double a valid window only if the doubled
window remains within \(N/2\).

A larger window should not be treated as better merely because the spectrum is
diffuse. Tail variance provides a threshold screen that governs window
refinement, while process assessment decides whether decomposition proceeds.
For this reason, \pkg{tseda} stops decomposition with the process-assessment
screen rather than forcing structure by choosing a larger window.
The selected window is where process assessment begins. It is not a period estimate,
a measure of meaningful variance, or evidence of an underlying process. Analysts
can override it and compare alternative windows.

Process assessment is described in Section~\ref{process-assessment}. If the
result permits structure characterization, the grouping procedure described in
Section~\ref{grouping} develops trend, periodic, and residual components.

\subsection{Process assessment and classification}
\label{process-assessment}

Process assessment is the initial ordered routing procedure within the
assessment methodology. Its evidence is directly connected to decomposition
suitability and to the resulting \code{proceed}, \code{stop}, or \code{qualify}
action. Downstream evidence may support an action or require the analyst to
qualify the interpretation within the selected scope.

Stage 1 computes one SSA spectrum for the level series and assesses whether
it is diffuse or organized. A diffuse spectrum is routed to \code{noise}.
An organized spectrum proceeds to Stage 2. Invalid or out-of-calibration
input produces \code{unidentified}.

Stage 2 computes a second SSA spectrum after first differencing. It applies a
set of persistence criteria drawn from the time-series literature and common
statistical software practice:

\begin{itemize}
\item leading spectral concentration;
\item spectral decay;
\item EOF smoothness;
\item diffuse differenced concentration;
\item level/difference ADF behaviour; and
\item level KPSS behaviour.
\end{itemize}

Each criterion that matches contributes one point to the six-point persistence
score. The score acts as an operational routing heuristic, combining related
indicators without treating their point count as a formal test.
\ref{app:process-specification} gives the exact Stage 1 and Stage 2 equations and default constants. If \(P \ge 5.0\), the series is routed
to \texttt{persistence}; the cutoff is configured as 5.0 in the implementation.
A stationary high-persistence pattern can also be affirmative when lag-one
autocorrelation is at least 0.55 and differenced concentration is at most 0.55.
Section~\ref{threshold-sensitivity-analysis} separately examines sensitivity of
the window-refinement threshold \(\tau\), not of the persistence score cutoff.
If persistence is not supported, an organized and valid series is routed to
\code{structure}.

The \code{structure} route means that the spectrum is organized and the
persistence screen was not affirmative. Trend shape, grouping, periodicity,
reconstruction, and residual validation are downstream tasks. Their evidence
informs a \code{proceed}, \code{stop}, or \code{qualify} analytical action
without changing the initial process route.

\begin{figure}
\centering
\includegraphics[width=\textwidth,height=\textheight,keepaspectratio,alt={Evidence-based workflow from ordered input to decision.}]{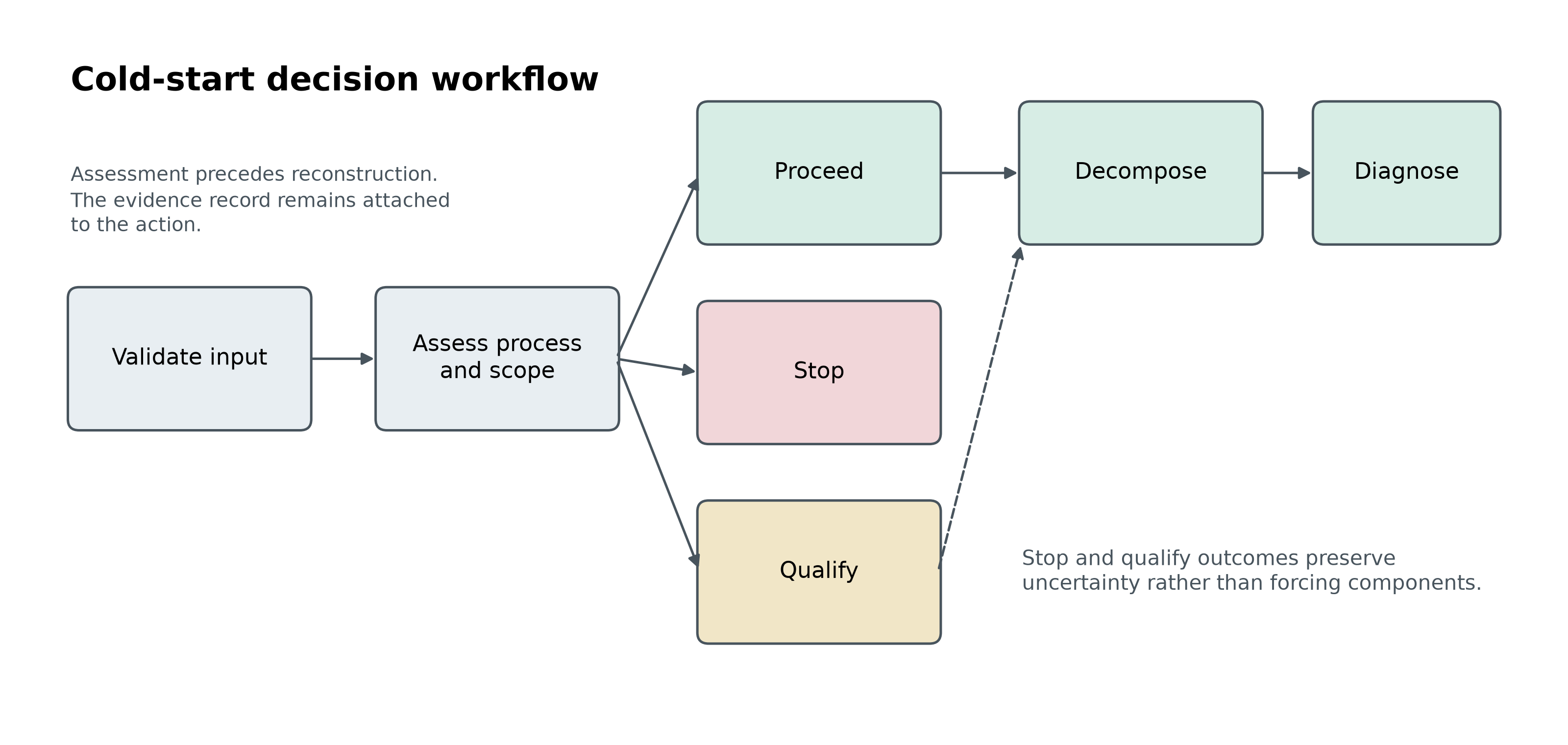}
\caption{Evidence-based workflow from ordered input to decision.}
\label{fig:evidence-workflow}
\end{figure}

The exact tests and configuration are documented in the process-assessment
reference \citep{tseda2026}. Figure~\ref{fig:evidence-workflow} summarizes the
workflow, and Table~\ref{tab:process-outcomes} maps each process route to its
analytical action.

\begin{table}[htbp]
\centering
\caption{Initial process routes and their resulting analytical actions.}
\label{tab:process-outcomes}
\footnotesize
\setlength{\tabcolsep}{3pt}
\begin{tabular}{>{\raggedright\arraybackslash}p{0.16\linewidth}>{\raggedright\arraybackslash}p{0.34\linewidth}>{\raggedright\arraybackslash}p{0.16\linewidth}>{\raggedright\arraybackslash}p{0.26\linewidth}}
\toprule
Process route & Meaning & Analytical action & Principal next step \\
\midrule
\code{noise} & The level-series SSA spectrum is diffuse. & \code{stop} & Use stochastic or domain-specific analysis rather than deterministic reconstruction. \\
\code{persistence} & The organized spectrum has affirmative stochastic-persistence evidence. & \code{stop} & Use persistent or differenced-model analysis rather than deterministic reconstruction. \\
\code{structure} & The spectrum is organized, but stochastic persistence is not affirmative. & \code{proceed} or \code{qualify} & Continue to trend, periodicity, and residual assessment when the downstream evidence is supported; qualify weak or contradictory evidence. \\
\code{unidentified} & Input or operating conditions are invalid or outside calibration. & Repair/re-examine & Validate or repair the input, or review scope and calibration before assigning a route or action. \\
\bottomrule
\end{tabular}
\end{table}

The ordered screen routes diffuse noise and stochastic persistence before
candidate trend or periodic structure is interpreted. A \code{structure} route
permits downstream decomposition; \code{qualify} marks weak or contradictory
component evidence that requires sensitivity, scope review, or domain
corroboration. A qualified result does not add a fourth process route.

\subsection{Worked examples: consequences of decomposition without prior signal
assessment}\label{worked-examples}

The following examples are comparative methodological demonstrations. They
illustrate the risks of applying decomposition before signal assessment; they
are not a comprehensive benchmark or formal ablation study.

\subsubsection{Example A — Coffee prices: misleading interpretation of a plausible decomposition}

\begin{figure}[htbp]
\centering
\includegraphics[width=0.95\textwidth,height=0.45\textheight,keepaspectratio]{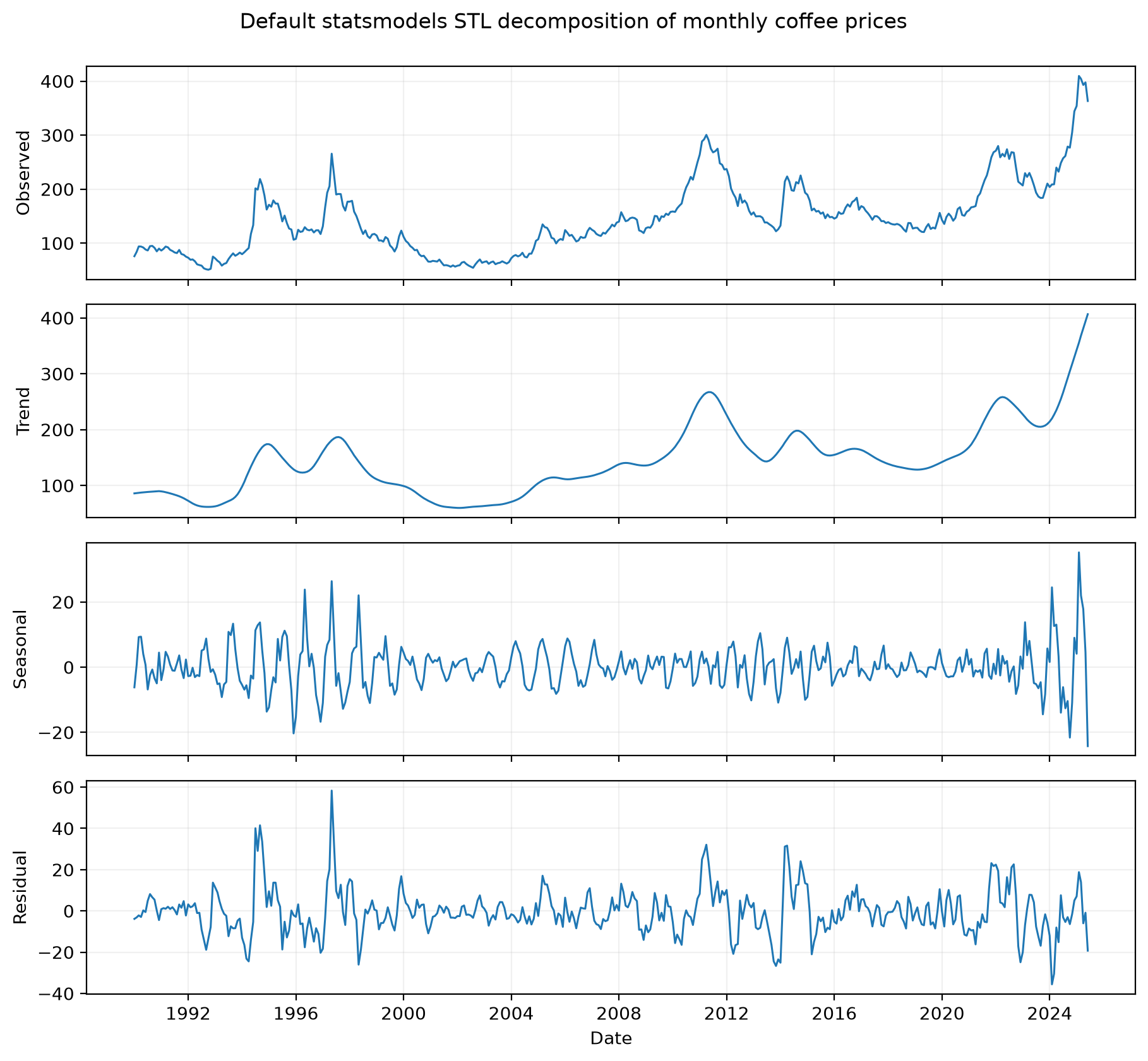}
\caption{Default statsmodels STL decomposition of the 426-observation monthly coffee-price series. With a pandas monthly datetime index, the period is inferred as 12; seasonal and trend smoothing parameters retain their library defaults.}
\label{fig:coffee-stl-default}
\end{figure}

Consider an analyst who receives the 426-observation monthly coffee-price series
and wants to understand its variation before choosing a subsequent model. The
analyst applies statsmodels STL with default settings. The monthly datetime
index infers a seasonal period of 12; the resulting trend, seasonal, and residual
components can then be inspected (Figure~\ref{fig:coffee-stl-default}). STL can produce
a numerically coherent decomposition; the smooth components need not look
implausible for the reconstruction to be only a representation of the observed
series.

On the direct-analysis path, recognizable trend and seasonal components can
encourage the analyst to characterize an underlying trend or recurring pattern.
The reconstruction separates the observed variation into visually interpretable
shapes, but component meaning remains to be established by process and scope
evidence.

The same series is entered into the \pkg{tseda} process assessment. For the full
history and active scope, the recorded result is \texttt{stochastic\_persistence};
deterministic trend and seasonality are therefore not assigned, and no verified
period is retained. The result directs attention toward persistent or
differenced-process methods rather than deterministic reconstruction.

The tseda message associated with this evidence is:

\begin{quote}
\small
Stochastic persistence is consistent with a random walk, persistent AR
process, or another stochastic trend. For a pure random walk, visual smoothing
can create pareidolia—the tendency to see meaningful patterns in random/stochastic
variation. Do not interpret smooth SSA level modes as deterministic trend or
seasonality. This tool is not the right exploration choice for the level process.
Investigate a random-walk, ARIMA/differenced, local-level, or state-space model.
If that analysis produces a separately defined residual, innovation, or differenced
series, it may be submitted as a new analysis only after it independently passes
cadence and identifiability checks.
\end{quote}

The two paths use the same data and can apply the same decomposition, but prior
assessment changes its interpretation. Visually smooth low-frequency variation
can arise from stochastic persistence, so the decomposition remains a numerical
representation while persistent-process modelling receives the primary focus.
This example shows that assessment governs how a decomposition is selected and
interpreted.

\subsubsection{Example B — Synthetic 3-hour, 11-hour, and 24-hour structure}

This controlled example uses 1,000 hourly observations generated from three
sinusoidal components: 3-hour, 11-hour, and 24-hour periods. Gaussian noise is
added with a standard deviation equal to 5\% of the deterministic signal RMS,
producing an empirical signal-to-noise ratio of approximately 26.23 dB. The
synthetic construction fixes the ground truth and permits the 24-hour, 11-hour,
and 3-hour components to be identified without ambiguity. The seed, exact
construction, and command are retained in the executable notebook.

The series has hourly sampling, so 24 hours is the natural first period an
analyst might choose without prior exploration. That 24-hour choice provides a
blind, sampling-based starting point rather than prior evidence about all
seasonalities. The example therefore compares decomposition after a direct
24-hour specification with the more comprehensive structural assessment produced
by \pkg{tseda}. Detailed component identification and verification are described
in the worked examples distributed with the \pkg{tseda} repository.

\begin{figure}[htbp]
\centering
\includegraphics[width=0.95\textwidth,height=0.50\textheight,keepaspectratio]{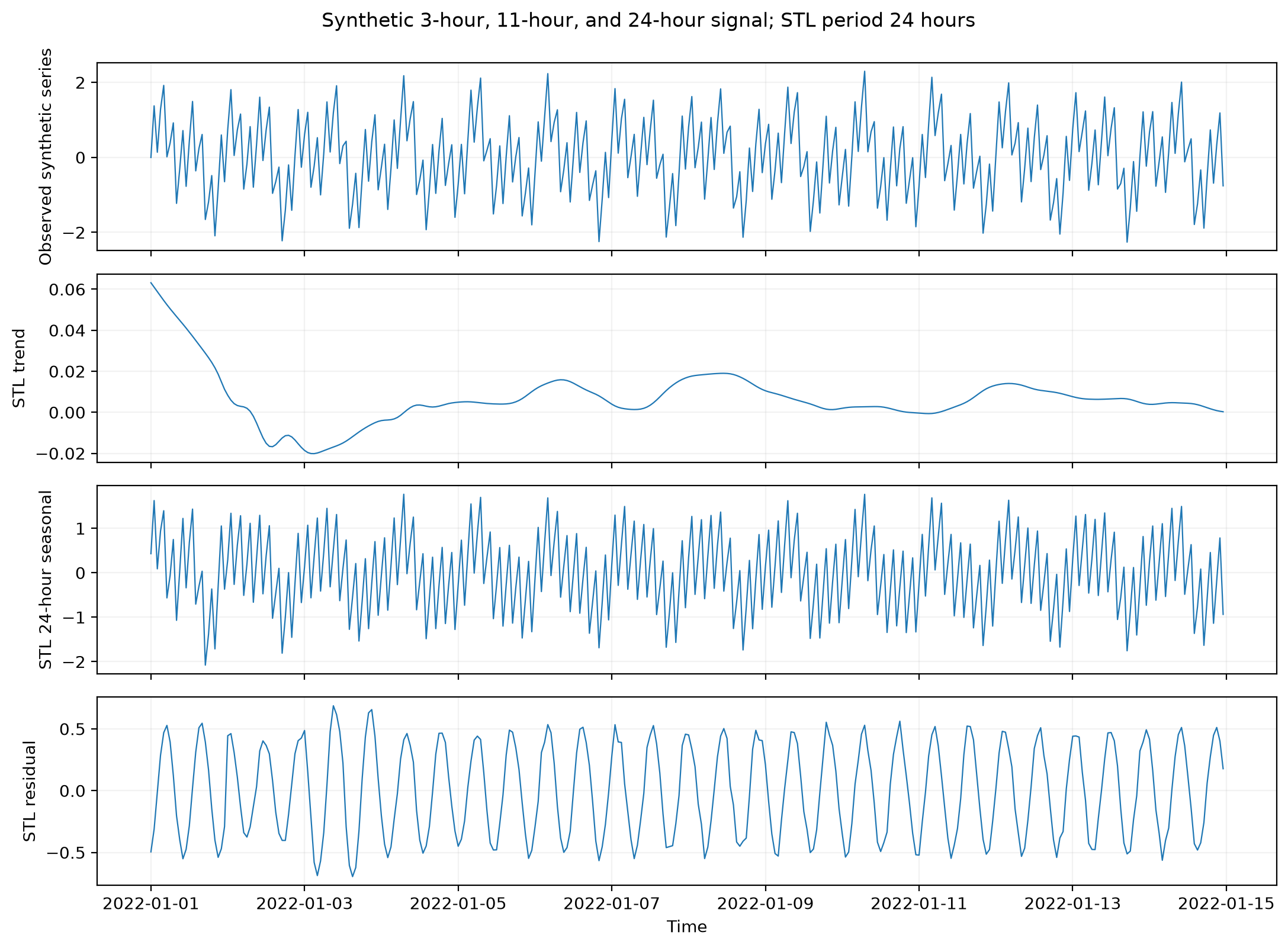}
\caption{Synthetic 1,000-hour series containing 3-hour, 11-hour, and 24-hour sinusoidal components with 5\% signal-RMS Gaussian noise. STL is configured only for period 24 hours. tseda 5.2 accepts periods of 3.0, 10.989, and 23.81 hours and reports 24-hour and 168-hour candidates.}
\label{fig:synthetic-stl-tseda-3h-11h}
\end{figure}

The analyst supplies only a 24-hour operating cycle to STL, using
\code{period=24}. STL therefore reports a numerically coherent 24-hour seasonal
component, but it does not determine the 3-hour and 11-hour components as
configured scales. Its complete periodic structure is therefore not represented,
even though the decomposition remains useful for the 24-hour component
(Figure~\ref{fig:synthetic-stl-tseda-3h-11h}).

The tseda process assessment routes the series to \code{structure} and marks
decomposition suitability as \code{suitable}. It uses a default 24-hour window
and accepts periods of 3.0, 10.989, and 23.81 hours. The period evidence also lists 24 and
168 hours as candidates. These results therefore demonstrate
period discovery and candidate generation, but they do not establish every
known generator period or provide verified components for both scales.

The advantage of the assessment is that, after supplying only the 24-hour
operating scale to STL, tseda exposes organized 3-hour, 11-hour, and 24-hour evidence and additional
24-hour and 168-hour candidate scales from the same signal. The configured STL
result remains limited to the period specified by the analyst. Candidate periods
require subsequent verification and interpretation; they are not converted into
confirmed seasonal components without the package's acceptance checks.

Together, these examples demonstrate two different risks. Interpretation risk
occurs when a plausible decomposition encourages an unsupported view of
stochastic variation. Specification risk occurs when a decomposition configured
for an incomplete representation of the signal leaves important structure
inadequately represented. Both motivate assessment before selecting and
interpreting decomposition methods.

\subsubsection{Grouping}\label{grouping}

After a \code{structure} route permits downstream work, grouping divides
the spectrum into candidate trend, periodic, and residual components. A
\code{proceed} or \code{qualify} action determines whether this step follows the
initial process assessment.

\medskip
\noindent\textbf{Residual-noise identification:}

The first grouping task is to determine where the noise floor begins in the
eigenspectrum. This separates candidate signal components from the residual tail
before trend or periodic components are assigned. A Kneedle-style elbow
\citep{satopaa2011kneedle} in the normalized log
eigenspectrum identifies the candidate noise floor. Kneedle selects the
point of greatest positive deviation from the line joining the spectrum
endpoints, where a steep signal decline transitions toward the flatter
residual tail. An alternative variance-threshold mode may instead retain
the smallest leading pool that reaches a configured fraction of total
eigenvalue variance. Minimum signal and noise component counts preserve
an identifiable reconstruction. The implementation and noise-floor
procedure are specified in the process and decomposition references
\citep{tseda_process_classification,tseda_decomposition_spec}.

\medskip
\noindent\textbf{Seasonality identification:}

We now discuss identifying seasonal components within the signal pool of the
eigenspectrum. Within the signal pool, neighboring eigenvalues are compared. Eigenvalues
that are close may represent an oscillating pattern moving in two related
directions:
\[
\frac{\lvert\lambda_i-\lambda_{i+1}\rvert}
     {\max(\lambda_i,\lambda_{i+1})}
\le \delta_{\text{eig}}.
\]
The corresponding pattern must also show phase-quadrature-like behaviour, so
that one part leads the other by a consistent shift
\citep{golyandina2001ssa,golyandina2010parameters}. One smooth mode, or two
independent smooth modes, is not enough. This is therefore a candidate
oscillation, not yet seasonality. The default grouping tolerance is
\(\delta_{\mathrm{eig}}=0.20\), capped at \(0.10\) for the first eigenpair.

The reconstructed candidate is then linearly detrended so that gradual trend
does not make it look periodic. FFT analysis estimates the repeating interval
and checks whether it agrees with the candidate period. Enough complete cycles
must also be present. These checks show whether the pattern repeats, rather
than merely rising or falling smoothly.

A persistence safeguard then tests whether the candidate could belong to a
mixed process. A persistent series can contain smooth shapes that look repeated
even when that repetition is mostly stochastic. For the selected candidate,
the implementation fits a stationary AR(1) process and compares the candidate
with 99 synthetic series generated from that fitted persistent-noise
reference. This Monte Carlo comparison challenges an already identified
candidate; it does not discover a new period.

The Monte Carlo comparison serves as a conditional screening check against the
fitted AR(1) persistent-noise reference for the selected candidate. With 99
simulations, its p-value is coarse and candidate selection can affect the result;
workflow-level false-period frequencies provide empirical evidence for the
complete procedure.

Only a pair that passes cycle support, pair structure, period agreement,
independent spectral evidence, persistence, and feasible robustness checks is
assigned to \code{Seasonality}. Persistence and periodicity can coexist, so a
verified pair may remain in a mixed series while persistence-only behaviour is
not promoted to \code{Seasonality}.

\paragraph{Trend identification}
\nopagebreak
Remaining eligible singleton components
that are not assigned to \code{Seasonality} are provisional trend
components.

\medskip
\noindent\textbf{Residual and persistence diagnostics:}

After trend and seasonality are characterized, the remaining work is residual
characterization. Components supported as stochastic persistence are reported
separately. Because \pkg{tseda} is an exploratory tool rather than a modelling
tool, its residual stage stops with serial-correlation characterization such as
the Durbin--Watson statistic. The appropriate noise model or operational analysis
depends on the downstream use of the signal and may require forecasting,
monitoring, or other methods beyond the scope of this workflow
\citep{tseda_process_classification,tseda_seasonality_verification}.

\subsection{Regimes and analytical scope}\label{regimes-and-analytical-scope}

A textbook decomposition is often illustrated with a stationary series.
\pkg{tseda} instead supports repeated analysis of the same evolving series as
new observations arrive. Operational time series often change because of system,
policy, sensor, or process variation. Decomposition is therefore linked to an analytical scope:
the full series describes retrospective behaviour, while a recent coherent
segment describes current behaviour. These views can lead to different conclusions
and are retained as separate evidence, not competing process routes.

First, the analyst chooses the scope. The full series is appropriate for
historical questions. The active segment is appropriate for current behaviour
and can be reassessed as new observations arrive.

Next, \pkg{tseda} uses PELT \citep{killick2012pelt}, implemented through
\pkg{ruptures} \citep{truong2020ruptures}, to propose candidate level or
distribution boundaries. PELT is an established change-point method, and
\pkg{ruptures} is the established implementation used to expose it. The series
is centred and scaled before segmentation. PELT seeks piecewise-constant
segments and charges \(\beta=2\log n\) for each additional boundary. The
default L2 cost detects changes in level. The optional RBF cost compares
segment distributions and is appropriate when variance, shape, or distribution
changes are of interest. At most five regimes are retained, with additional
boundaries thinned.

For each candidate boundary,

\[
b_0 < b_1 < \dots < b_m < b_{m+1} = n + 1.
\]

Here, \(b_j\) is a candidate segment boundary and \(n\) is the number of
observations. Mean or level changes are the default basis.
Variance-sensitive segmentation should be considered when changes in residual
or distribution behaviour matter for the use case.

The final regime must contain enough observations for the selected cadence.
Table~\ref{tab:cadence-minimum-length} gives the cadence-specific minimum lengths.

\begin{table}[htbp]
\centering
\caption{Cadence-aware minimum length for the active regime.}
\label{tab:cadence-minimum-length}
\small
\begin{tabular}{lr}
\toprule
Cadence & Minimum final-regime length \\
\midrule
Weekly or monthly & 12 observations \\
Daily & 90 observations \\
Hourly & 504 observations \\
Sub-hourly & At least one day of observations \\
\bottomrule
\end{tabular}
\end{table}

If the final PELT segment is too short, \pkg{tseda} expands backward.
Exponentially decreasing weights give recent observations greater influence.
For half-life \(h\),

\[
\alpha = 1 - \exp\left(-\frac{\log 2}{h}\right), \qquad
w_k = \alpha(1-\alpha)^k,
\]

where \(h\) is the number of observations after which a weight is halved,
\(\alpha\) is the decay factor, and \(w_k\) is the weight assigned to an
observation \(k\) positions before the current observation. The look-back
includes the shortest backward interval whose cumulative weight reaches 95\%,
subject to the cadence minimum. The default half-life is 30 observations.
This adjusted active window is a stability compromise that extends the
look-back only far enough to meet the cadence requirement.

Change-point analysis can also be applied after decomposition. This advanced
feature is available through the Notebook API, but it is not required for a
first-pass analysis. The analyst can examine changes in trend, seasonal
amplitude or phase, or residual variance separately.

A change in a dominant component may be consequential for model alignment.
A change in a low-variance residual component may instead indicate a change in
noise behaviour. These interpretations are qualitative and must be checked against
the component, use case, and external domain evidence.

Finally, \pkg{tseda} retains the full series, PELT boundaries, and adjusted
active window as separate evidence views. The analyst should state what is
segmented, which segment is analysed, and whether boundaries apply to the raw
series or to a reconstructed component or residual.

\subsection{Evidence record}\label{evidence-record}

The evidence record documents how the result was produced. It preserves the
assessments and settings needed to review or repeat a run.

Each run retains the input, validation result, cadence, configuration,
segmentation, process assessment, decision, decomposition diagnostics,
recommendation, and errors. A schema version, run identifier, timestamp,
and software version support reproduction. The report is rendered from this
record rather than from an unexplained post hoc narrative.

\subsection{Interpretation}\label{interpretation}

Given an unfamiliar raw series, \pkg{tseda} provides an immediate provisional
context. It organizes spectra, persistence checks, residual diagnostics,
periodicity tests, and decomposition evidence into routes for diffuse noise,
stochastic persistence, organized structure, or unidentified evidence. It serves
as a starting point for operational planning and model selection.

The route changes the methods and plans that are appropriate for the signal.
A \code{noise} route does not support interpreting a smooth trend or recurring
component. The analyst should treat the variation as diffuse and consider
stochastic monitoring or control-oriented methods rather than deterministic
reconstruction.

A \code{persistence} route requires a different planning model. Low-frequency
shapes can look like a trend even when they arise from sustained random
movement. The analyst should consider differencing or persistent-process
models rather than forecasting or explaining a smooth deterministic trend.

A \code{structure} route supports a conditional move toward trend,
periodicity, reconstruction, and residual assessment. A \code{proceed} decision
permits this work when the downstream checks are sufficiently supported.
A \code{qualify} decision marks weak or contradictory evidence that requires
review before the result is used for planning or interpretation.

For a stable, valid series, the assessment normally routes the signal to one
of the process outcomes described above. Edge cases can depart from this
pattern.

A real series may contain several behaviours at once, including persistence,
periodicity, smooth trend, and diffuse residual variation. Process routing and
downstream component evidence are therefore distinct: persistence and
periodicity can coexist, and an apparent component may be conditional on the
selected scope. The \code{unidentified} route covers both invalid input and
indeterminate evidence. Invalid input, such as irregular or insufficient data,
should be repaired or regularized. Valid input that remains outside the
configured operating envelope should prompt sensitivity, scope, or calibration
review rather than a forced process label.

The result can guide the next choice of methods. Noise and persistence routes
may lead toward stochastic, differenced, or autoregressive models, whereas
structure routes may lead to reconstruction, smooth/GAM modelling, or component
filtering, as well as informing context-window selection for downstream
forecasting models. These choices depend on
whether the analyst is forecasting, monitoring behaviour, planning operations,
or isolating a component for further study.

The evidence record makes this process auditable: the analyst can review the
selected scope, settings, reasons for the route, period and residual evidence,
and sensitivity to scope or thresholds. The final takeaway is practical:
\pkg{tseda} tells an analyst where to stop, proceed, qualify, repair,
or re-examine a raw series before selecting the next modelling or decomposition
method.

\section{Software design and
auditability}\label{software-design-and-auditability}

The submitted package is \pkg{tseda} 5.2, distributed under the MIT license
and supporting Python 3.12 or later. Its source, package metadata, dependency
lockfile, bundled data, tests, and executable experiment runners are retained
under \texttt{software/tseda/}. This location is intentional: it is the package
root of the supplementary bundle, and the implementation itself is under
\texttt{software/tseda/src/tseda/} rather than a publication-root \texttt{src/tseda/}.

\begin{figure}
\centering
\includegraphics[width=\textwidth,height=\textheight,keepaspectratio,alt={Operational flow from source system to decision-ready signal.}]{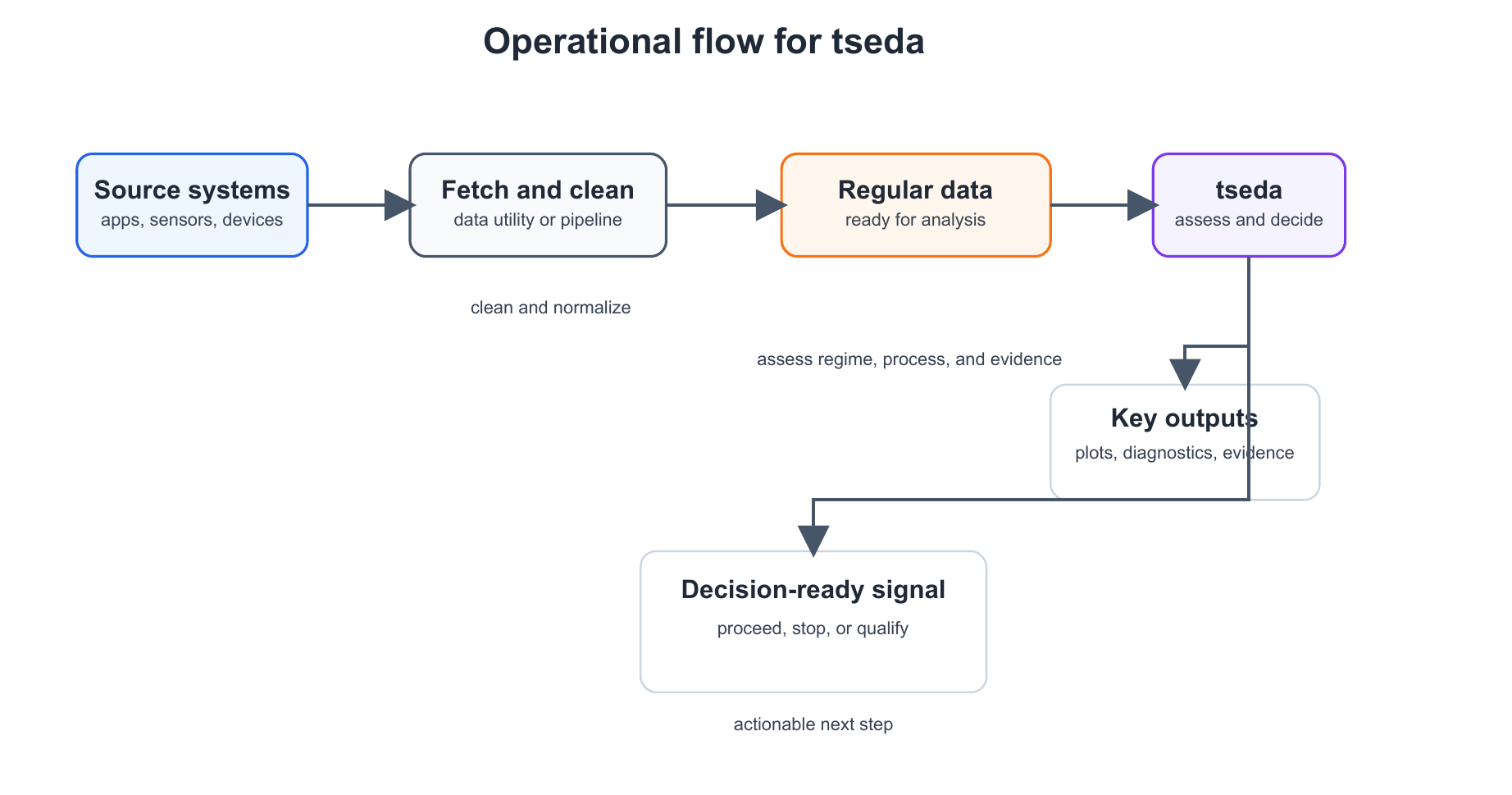}
\caption{Operational flow from source system to decision-ready signal.}
\label{fig:operational-workflow}
\end{figure}

\subsection{Functional workflow and interfaces}\label{functional-workflow-and-interfaces}

The software organizes one operational workflow (Figure~\ref{fig:operational-workflow}). First, it loads and validates
a regularly sampled numeric series and infers its cadence. It then obtains
process and decomposition-suitability evidence and presents exploratory plots
that allow an analyst to compare numerical assessment with the shape and
behaviour of the raw signal. Time-series assessment is primarily developed
through inspection of plots and visual evidence: numerical diagnostics support
that judgment but do not replace it. The interface therefore correlates process,
suitability, window, grouping, component, residual, and scope assessments with
plots of the same series and analysis context. For a suitable result, the
interface exposes default SSA window and component-grouping assessments; the
analyst can review them, change the window or assignments, and compare the
resulting trend, periodic, residual, persistence, and noise evidence.

Model order is investigated through eigenvalue and cumulative-variance views,
component reconstructions, residual behaviour, and the change in explained
variance when components are added or removed. STL and MSTL are conditional
comparisons with documented seasonal periods, and their results describe
reconstruction fit for the declared configurations.

The Dash interface provides an installed, plot-driven workflow for first-pass
assessment without a development setup. The Notebook API provides the same core
workflow for scripted, repeatable, and ad hoc analysis. It is a superset of the
browser workflow: it permits custom preprocessing, explicit reconstruction
maps, and further filtering or analysis over the remaining signal. The public
interfaces do not define STL or MSTL as internal \pkg{tseda} decomposition
engines, and no dedicated removal or detrending method is implied.

Both interfaces call the same core implementation. Results are expressed through
one shared result structure rather than separate browser and Notebook engines,
which preserves the numerical evidence, effective configuration, and analyst
scope across interfaces.

\subsection{Evidence capture and knowledge logging}\label{evidence-capture-and-knowledge-logging}

The evidence record is a structured report of how an assessment was produced,
as defined in Section~\hyperref[evidence-record]{2.4}. The Notebook API provides
methods to \code{build}, \code{validate}, \code{serialize}, and \code{save}
this record. Records can be exported as standard JSON or human-readable artifacts
and, when requested, logged to KMDS as RDF/XML for later append, update, or
knowledge-graph analysis.

\subsection{Algorithm documentation and configuration}\label{algorithm-documentation-and-configuration}

Algorithm choices are grounded in published SSA and time-series literature and
established statistical and software practice. The implementation also uses
common diagnostics and segmentation, frequency, residual, and persistence
methods described in the package documentation. The canonical algorithm
references are retained in the package reference documentation
\citep{tseda_algorithm_reference}, including process assessment, window
selection, and seasonal decomposition.

Parameters affecting process routing, window selection, grouping, and residual
assessment are configurable rather than hidden assumptions. Effective settings
are recorded with each evidence record. A deployment should calibrate these
parameters against a representative input workload and representative expert
judgment. The simulation and sensitivity sections later in this paper illustrate
how routing and operating performance change across configured process routes
and thresholds. Users can inspect or modify the documented implementation;
custom preprocessing, filtering, and additional analyses are supported through
the Notebook API.

\subsection{Reproducibility}\label{reproducibility}

The submitted software environment is specified by Python 3.12 or later,
\texttt{software/tseda/pyproject.toml}, and the frozen package dependencies in
\texttt{software/tseda/uv.lock}. The source, bundled data, tests, algorithm
documentation, and experiment runners are retained together so that the reported
analyses can be repeated from a single repository snapshot. The publication
bundle and manuscript sources are retained in the tagged
\texttt{tseda\_pub\_dev} snapshot \citep{tseda_pub_dev2026}. Checksum manifests
provide integrity checks for package dependencies, benchmark inputs, and
generated study artifacts.

\begin{sloppypar}
The package test suite is run with \texttt{make test-tseda}. The real-world
benchmark and SSA/STL/MSTL comparison are run with
\texttt{make real-world-benchmark} and
\texttt{make real-world-comparison}; process screening is run with
\texttt{make process-screening-5}; and window-refinement $\tau$ sensitivity is run with
\texttt{make sensitivity-analysis}. The staged \texttt{make reproduce-submission}
target executes the package, real-world benchmark, process-screening, sensitivity,
and comparison stages according to the selected scripts.
\end{sloppypar} In particular, the
sensitivity study uses
\nolinkurl{software/tseda/experiments/run_sensitivity_analysis.py} and records
paired raw, summary, confirmation, and report artifacts under
\texttt{results/sensitivity/}.

Each runner records package and source provenance, Python and platform metadata,
seed streams, effective settings, commands, and output locations alongside the
raw and summarized results. Reproduction claims therefore refer to the specific
runner and artifact directory supporting each study rather than combining
package tests, simulation, sensitivity, real-world, and comparison evidence into
an unsupported package-level claim.

\section{Simulation Studies of tseda}\label{simulation-studies-of-tseda}

\subsection{Purpose}\label{purpose}

The configuration in \pkg{tseda} is informed by published methods, survey work,
and experiments on simulated and real-world data. It also leaves an
application-specific question: how should process assessment perform for the
mix of series expected in a particular setting? This section evaluates that
question using a controlled synthetic study.

The study assesses \pkg{tseda} 5.2 under known data-generating processes.
For each process route and sample length, it estimates the probability that
full-series analysis assigns the series to each route: diffuse noise,
stochastic persistence, organized structure, or indeterminate evidence. Thus,
the synthetic classes provide known labels. In a real-world setting, the same
routing and interval calculations can use labels supplied by a human expert for
a representative workload.

An AR(1), or first-order autoregressive, process is
\(x_t=\phi x_{t-1}+\epsilon_t\), in which each observation inherits part of the
preceding observation. Here, \(x_{t}\) is the observation at time \(t\), \(\phi\)
is the persistence coefficient, and \(\epsilon_t\) is a new random innovation.
Signal-to-noise ratio (SNR) compares deterministic signal variance with
additive Gaussian noise variance; a logistic trend is smooth and S-shaped, and
period \(P\) repeats every \(P\) observations.

The design includes diffuse noise, weak finite memory, stationary and
persistent AR behaviour, random walks, drifted random walks, trend-only signals,
trend and period-7 seasonality, and mixed signals combining smooth structure
with serially dependent errors. PELT segmentation, active-regime selection,
and change-point outcomes are outside this synthetic routing matrix. Evaluating process-routing boundaries requires holding the analytical
scope fixed; introducing structural breaks into the primary matrix would conflate
process-routing behaviour with use-case-specific segmentation choices.
Where an application requires tuning change-point sensitivity (such as PELT
penalty scaling or active-regime look-back half-life), practitioners can evaluate
those trade-offs directly using the paired sensitivity-calibration protocol
demonstrated for $\tau$ in Section~\ref{threshold-sensitivity-analysis}; the same paired protocol can be applied to PELT penalties or active-regime look-back.

The results support application-specific calibration when expert judgment
provides process labels for a representative workload.

\subsection{Design}\label{design}

All software versions, configuration thresholds, simulation cells, and
replication counts were fixed prior to held-out validation. Every case uses
full-series analysis. The default design uses 100 independent replications per
generator cell, while the run count, batch size, seed stream, and output
directory remain configurable.

The sample lengths are \(N \in \{60,150,400,1000,2000\}\). Structured signals
with additive noise use SNR values 2, 5, and 10. The matrix includes white
noise; negative and weak finite-memory AR/MA controls; gray-zone AR
$\phi=0.5,0.6$ (moderate persistence for which the operating rules provide
indeterminate or out-of-calibration evidence rather than a fixed route);
high-persistence AR $\phi=0.8,0.9,0.95$; positive MA boundary
values $\theta=0.5,0.6,0.8$; random walks; drifted random walks; trend-only
signals; trend plus period 7; and trend or seasonality mixed with stationary
$\mathrm{AR}(1)$ innovations. The Cartesian cell list and replication count
were fixed before held-out validation.

For deterministic signal \(s_t\), additive Gaussian noise is generated with

\[
\sigma_\epsilon = \frac{\mathrm{sd}(s_t)}{\sqrt{\mathrm{SNR}}}, \qquad x_t = s_t + \epsilon_t.
\]

The deterministic components are defined as follows:

\[
\begin{aligned}
  s_t &= \frac{2}{1+\exp\{-\text{time}_t\}},
    &&\text{logistic trend, where \(\mathrm{time}_t\) ranges evenly from \(-3\) to \(3\);}
  \\
  s_t &= 3\sin\left(\frac{2\pi t}{7}\right),
    &&\text{period-7 component.}
\end{aligned}
\]

The finite-memory stochastic components are

\[
\begin{aligned}
  x_t &= \phi x_{t-1}+\epsilon_t,
    &&\text{AR(1) noise, initialized by
       \(x_0=\epsilon_0/\sqrt{1-\phi^2}\);}
  \\
  x_t &= \epsilon_t+\theta\epsilon_{t-1},
    &&\text{MA(1) noise.}
\end{aligned}
\]

For mixed trend or seasonality with AR(1) error,
\(x_t=s_t+u_t\), where \(u_t=\phi u_{t-1}+\epsilon_t\) is initialized
consistently with the selected persistence coefficient.

Table~\ref{tab:simulation-processes} summarizes the synthetic process-routing
matrix and its intended diagnostic tests.

\begin{table}[htbp]
\centering
\caption{Synthetic process-routing matrix and intended diagnostic tests.}
\label{tab:simulation-processes}
\small
\begin{tabular}{>{\raggedright\arraybackslash}p{0.22\linewidth}>{\raggedright\arraybackslash}p{0.42\linewidth}>{\raggedright\arraybackslash}p{0.25\linewidth}}
\toprule
Reference truth & Construction & Main test \\
\midrule
Noise & White noise; AR finite memory at $\phi=-0.6,-0.3,0.1,0.2,0.3$; MA finite memory at $\theta = -0.6, -0.3, 0.1, 0.2, 0.3$ & Avoid false structure and false persistence. \\
Finite-memory boundary & MA finite memory at $\theta=0.5,0.6,0.8$ & Report MA boundary behaviour without assigning a fixed noise or persistence target. \\
Gray zone & AR(1) at $\phi=0.5,0.6$ & Report indeterminate or out-of-calibration evidence; do not force a false-route target. \\
Persistence & AR(1) at $\phi=0.8,0.9,0.95$; random walk, with and without drift & Detect persistence without treating low-frequency shape as structure. \\
Structure & Logistic trend; period-7 seasonality & Route organized structure to downstream component and period checks. \\
Mixed & Trend plus AR(1) error; trend plus period-7 seasonality plus AR(1) error (`trend\_seasonality\_ar1`); seasonality plus AR(1) error, each with $\phi=0.3$ or $0.8$ & Preserve mixed truth and measure false stops or false persistence separately. \\
\bottomrule
\end{tabular}
\end{table}

The seed schedule uses separate streams for pilot work, calibration, held-out
validation, and application bootstrapping. Every seed and case-construction rule
is recorded. Validation seeds and cases cannot be used to choose thresholds or
acceptance targets. Held-out results preserve `unidentified` outcomes and report
invalid, missing-evidence, and outside-calibration reasons separately.

\subsection{Outcome measures}\label{outcome-measures}

The primary outcome is the held-out process route: \code{noise},
\code{persistence}, \code{structure}, or \code{unidentified}. Stage 1
organization and Stage 2 persistence evidence are reported separately.
Route success is defined within each true class and sample length. False-
structure and false-persistence rates are reported separately for noise,
random-walk, stationary AR, and mixed subtypes.

The principal route outcomes are recall rates:

\[
P(\text{route} = r \mid \text{true class} = r),
\]

where the route and true class match. Precision is the complementary
conditional quantity:

\[
P(\text{true class} = r \mid \text{route} = r).
\]

The decomposition suitability and decision state are secondary outcomes.
\textbf{Suitability} records whether deterministic reconstruction is supported;
\textbf{decision state} compares the observed \code{proceed}, \code{stop},
\code{qualify}, or repair/re-examination action with the frozen expectation for
that case. Component trend, period, reconstruction, residual, or Durbin--Watson
outcomes are downstream measures and must not change the process route.

Route strata and false-route strata use 95\% Wilson intervals. Exact counts,
denominators, and intervals are retained instead of rounded percentages alone.
A stratified bootstrap is used for application-mix power and precision: declared
class proportions remain fixed, held-out replicates are resampled within each
true class, and the weighted estimate is calculated in every replicate. Wilson
intervals are not applied directly to weighted application-mix combinations.

The report preserves the selected window, candidate windows, \(\rho_L\),
diffuse-spectrum statistic, threshold values, ADF and KPSS statistics,
lag-one autocorrelation, stage evidence, final route, suitability, and decision
state. These fields make route or decision differences auditable at the matching
sample length and generator subtype.

\subsection{Results}\label{results}

The held-out process-screening run analysed 25,500 independent series using
\pkg{tseda} 5.2. PELT segmentation, active-regime selection, terminal regimes,
change points, and variance shifts were outside the routing matrix. The run
retained full-series routing and kept process route, suitability, and decision
state separate. The reported routing figures evaluate the complete implemented
procedure, including the Stage 1 and Stage 2 assessments, persistence overrides,
rescue rules, and downstream routing conditions; they do not validate any
individual diagnostic independently. Table~\ref{tab:process-route-results}
reports the complete held-out route matrix.

\begin{table}[htbp]
\centering
\caption{Process-route accuracy by true class.}
\label{tab:process-route-results}
\small
\begin{tabular}{lrrrrr}
\toprule
True class & \(n\) & Noise & Persistence & Structure & Unidentified \\
\midrule
Noise & 9500 & 6751 & 1817 & 932 & 0 \\
Persistence & 4000 & 757 & 2681 & 562 & 0 \\
Structure & 12000 & 17 & 667 & 11316 & 0 \\
\bottomrule
\end{tabular}
\end{table}

Here is a summary of route recall for process routing based on the simulation studies.

\begin{table}[htbp]
\centering
\caption{Route recall and precision summary.}
\label{tab:route-recall-summary}
\small
\begin{tabular}{lrrrr}
\toprule
True class & Correct routes & Recall & 95\% Wilson interval & Precision \\
\midrule
Noise & 6751/9500 & 71.06\% & 70.14--71.97\% & 89.71\% \\
Persistence & 2681/4000 & 67.03\% & 65.55--68.46\% & 51.91\% \\
Structure & 11316/12000 & 94.30\% & 93.87--94.70\% & 88.34\% \\
\bottomrule
\end{tabular}
\end{table}

This run produced no unidentified outcomes.
Table~\ref{tab:false-route-results} reports selected false-route rates.

\begin{table}[htbp]
\centering
\caption{Selected false-route rates.}
\label{tab:false-route-results}
\scriptsize
\setlength{\tabcolsep}{1.5pt}
\begin{tabular}{>{\raggedright\arraybackslash}p{0.30\linewidth}>{\raggedleft\arraybackslash}p{0.10\linewidth}>{\raggedleft\arraybackslash}p{0.16\linewidth}>{\raggedright\arraybackslash}p{0.24\linewidth}>{\raggedleft\arraybackslash}p{0.12\linewidth}}
\toprule
True subtype & \(n\) & False structure & False non-structure route & Unidentified \\
\midrule
White noise & 500 & 6 (1.20\%) & 0 & 0 \\
Finite-memory AR/MA & 9000 & 926 (10.29\%) & 1817 routed to persistence & 0 \\
Gray-zone/high-persistence AR & 3000 & 463 (15.43\%) & 757 routed to noise & 0 \\
Random walk/drift & 1000 & 99 (9.90\%) & 0 & 0 \\
Trend only & 1500 & 0 & 127 (8.47\%) & 0 \\
Mixed trend/seasonality plus AR & 6000 & 14 routed to noise & 540 (9.00\%) & 0 \\
\bottomrule
\end{tabular}
\end{table}

The main result is that structure recognition is the workflow's strongest
operating task. Across the controlled study, 94.30\% of structure cases were
routed to \code{structure} (95\% Wilson interval 93.87--94.70\%). The 88.34\%
structure precision in Table~\ref{tab:route-recall-summary} is the precision
computed across the aggregate simulation confusion matrix. Under the separate
illustrative application mix of 60\% structure, 25\% persistence, and 15\% noise,
stratified bootstrap weighting of the class-specific false-route rates gives
91.9\% structure precision (91.5--92.3\%). These values therefore represent
different weighting schemes. They support using \code{proceed} or \code{qualify}
for structure assessment while retaining sensitivity analysis for the source and
length of the signal.

For practical use, an analyst should treat the absence of a \code{structure}
route as a prompt to review the assigned route, considering the observed
persistence or noise performance as well as the study's false-stop and
false-structure rates. Structure recognition is the central objective: dedicated
persistence or noise analysis remains appropriate for applications that prioritize
those classifications.

\subsubsection{Worked \texorpdfstring{$\tau$}{tau} sensitivity}\label{threshold-sensitivity-analysis}

This worked sensitivity study varies \(\tau=\) \nolinkurl{window_refinement.min_tail_spread},
the threshold for window refinement. When \(\rho_L\geq\tau\), the integer SSA window
is doubled, up to the maximum practical window.

The paired synthetic study uses trend plus period 7 with additive Gaussian
noise and SNR 1.5. The same seed is retained across
\(\tau=0.15,0.10,0.05,0.03\), with \(\tau=0.10\) serving as the default.
The reported outcomes are observation-scale reconstruction explained variance,
noise-pool component count and spectral share, and residual Durbin--Watson.

A fresh-seed confirmation repeats the default and \(\tau=0.03\) settings. In that
confirmation, mean explained variance was 79.58\% at \(\tau=0.10\) and
76.24\% at \(\tau=0.03\); mean Durbin--Watson was 2.768 and 2.383,
respectively.

In the bounded \(N=200\), SNR 1.5 paired study, changing \(\tau\) changed the
maximum integer window reached by the doubling refinement. The window was 5 at
\(\tau=0.15\); at \(\tau=0.10\), it was 5 in 197 replicates and 10 in 3; at
\(\tau=0.05\), it was 5 in 1 replicate and 10 in 199; and at \(\tau=0.03\), it
was 10 in 99 replicates and 20 in 101. Thus, the experiment directly shows how
changing the window size for this dataset affected reconstruction explained
variance and residual characteristics.

Mean explained variance was 79.19\%, 79.45\%, 84.30\%, and 75.11\%, respectively.
Mean residual Durbin--Watson was 2.788, 2.773, 2.451, and 2.347. Median
noise-component counts for completed analyses were 3, 3, 5, and 8, respectively.

For this dataset, \(\tau=0.05\) is the indicated operating choice among the
examined settings: it produced the highest mean explained variance and an
acceptable mean Durbin--Watson statistic while raising the median integer window
from 5 to 10 and changing the median noise pool from 3 to 5 components. Because
\(\rho_L\leq1/L\), the default \(\tau=0.10\) cannot discriminate spectral
configurations for windows greater than 10. Parameter sensitivity should be
repeated on representative application data with predeclared reconstruction and
residual criteria; these results do not establish 0.05 as a general optimum.

\begin{table}[htbp]
\centering
\caption{Window-refinement \(\tau\) sensitivity for \(N=200\) paired series (200 replications).}
\label{tab:tau-sensitivity}
\footnotesize
\setlength{\tabcolsep}{3pt}
\begin{tabular}{lrrrrrr}
\toprule
Setting & \(\tau\) & Final integer window (distribution) & Explained variance & Noise variance & Noise components (median) & DW \\
\midrule
Looser 0.15 & 0.15 & 5 (5:200) & 79.19\% & 20.81\% & 3 & 2.788 \\
Default 0.10 & 0.10 & 5 (5:197; 10:3) & 79.45\% & 20.55\% & 3 & 2.773 \\
Stricter 0.05 & 0.05 & 10 (5:1; 10:199) & 84.30\% & 15.70\% & 5 & 2.451 \\
Stricter 0.03 & 0.03 & 20 (10:99; 20:101) & 75.11\% & 24.89\% & 8 & 2.347 \\
\bottomrule
\end{tabular}
\end{table}

Real-world benchmark results are kept separate from this calibration. They
provide independent checks of the selected operating setting but do not determine
\(\tau\). A dataset-specific sensitivity study is appropriate for local parameter
selection; integrating a reusable sensitivity-analysis framework directly into
the software is therefore an area for future work.

\section{Results: Evaluation on Real-World
Datasets}\label{results-evaluation-on-real-world-datasets}

\subsection{Purpose and design}\label{purpose-and-design}

The benchmark uses 10 curated datasets with structural characteristics drawn
from the time-series literature or established analytical expectations.
Table~\ref{tab:headline-benchmark} summarizes the headline agreement outcomes,
and Table~\ref{tab:benchmark-provenance} lists the dataset, source, cadence,
preprocessing, and reference basis.

First, we fixed the expected process route and period for each series before
running \pkg{tseda}. Where independently documented literature established a
process or period, we used that peer-reviewed source. The remaining process and
period assumptions are explicitly prespecified analytical references for the
benchmark.

Second, we applied \pkg{tseda} 5.2 with no dataset-specific tuning. The
reported process and period agreement is shown in
Table~\ref{tab:benchmark-results}. A period is counted as recovered when it
matches the reference period within 15\%.

Third, we assessed the datasets as full series, as reported in the peer-reviewed
literature used to establish their process routes and periods.

Finally, we performed change-point analysis on these series. The results are
discussed in Section~\ref{active-regime-qualifications}.

\begin{table}[htbp]
\centering
\caption{Real-world benchmark provenance. Source details that are not
retained in the local benchmark artifacts are left explicit rather than
inferred.}\label{tab:benchmark-provenance}
\begingroup\tiny\renewcommand{\arraystretch}{0.88}\setlength{\tabcolsep}{0pt}\hyphenpenalty=10000\exhyphenpenalty=10000
\begin{tabular}{@{\hspace{8pt}}
  >{\raggedright\arraybackslash}p{0.10\linewidth}@{\hspace{8pt}}
  >{\raggedright\arraybackslash}p{0.17\linewidth}@{\hspace{8pt}}
  >{\raggedright\arraybackslash}p{0.11\linewidth}@{\hspace{8pt}}
  >{\raggedright\arraybackslash}p{0.15\linewidth}@{\hspace{8pt}}
  >{\raggedright\arraybackslash}p{0.34\linewidth}@{\hspace{8pt}}}
\toprule
Dataset & Source / coverage & Observations & Preprocessing & Reference basis \\
\midrule
coffee prices & Benchmark CSV; source not retained in artifact; 1990-01
to 2025-06 & 426 monthly & None reported & Persistence; prespecified
financial-series expectation \\
Biomass power & \mbox{ENTSO-E-derived} local energy data; 2018-04-12 to
2018-07-04 UTC & 1998 hourly & Trimmed biomass series & Trend;
prespecified benchmark expectation \\
Monthly car sales & Local benchmark CSV; 1960-01 to 1968-12 & 108
monthly & None reported & Period 12; annual monthly cadence \\
UCI air-quality CO & UCI Air Quality; 2005-01-07 to 2005-04-04 & 2000
hourly & Selected CO series truncation & Period 24; daily operational
cadence \\
NYC 311 resolution & NYC 311 open data; 2026-04-04 to 2026-05-04 & 721
hourly & Local signal field; no filter reported & Period 24; daily
operational cadence \\
Japan arrivals & FPP3-derived local series; 1981-01 to 2012-07 & 127
quarterly & None reported & Period 4; quarterly annual cycle \\
GOOG close & Hyndman-derived local series; 2013-02-25 to 2017-02-10 &
1000 daily & None reported & Persistence; prespecified financial-series
expectation \\
Hyndsight & FPP3-derived local series; 2014-04-30 to 2015-04-29 & 365
daily & None reported & Period 7; documented weekly cadence \\
Sunspot area & \mbox{Hyndman-derived} local series; 1874-05 to 2016-09 & 1709
monthly & None reported & Period 132; solar-cycle reference \\
U.S. consumption & FPP3-derived local series; 1960-01 to 2016-07 & 227
quarterly & None reported & Stationary irregular; prespecified
expectation \\
\bottomrule
\end{tabular}
\endgroup
\end{table}

\subsection{Process routing and period
discovery}\label{process-classification-and-period-discovery}

\begin{table}[htbp]
\centering
\caption{Headline outcomes across the selected real-world benchmark.}
\label{tab:headline-benchmark}
\small
\begin{tabular}{lr}
\toprule
Observed outcome & Count \\
\midrule
Agreement with prespecified full-series expectations & 10/10 \\
Documented benchmark periods recovered & 6/6 \\
Persistent series stopped & 2/2 \\
Periodic datasets in cross-method variance table & 6/6 \\
\bottomrule
\end{tabular}
\end{table}

\begingroup\footnotesize\setlength{\tabcolsep}{3pt}
\begin{table}[htbp]
\centering
\caption{Real-world process routes and recovered
periods.}\label{tab:benchmark-results}
\begin{tabularx}{\linewidth}{@{}
  >{\raggedright\arraybackslash}X
  >{\raggedright\arraybackslash}X
  >{\raggedright\arraybackslash}X
  >{\centering\arraybackslash}p{0.11\linewidth}
  >{\centering\arraybackslash}p{0.11\linewidth}
  >{\centering\arraybackslash}p{0.13\linewidth}@{}}
\toprule
Dataset & Expected process & Produced full process & \thead{Expected\\period} & \thead{Produced\\period} & \thead{Comparison} \\
\midrule
coffee prices & stochastic persistence & stochastic persistence & --- &
--- & Matches \\
biomass power generation & deterministic trend & deterministic trend &
--- & --- & Matches \\
monthly car sales & periodic & periodic & 12.00 & 12.00 & Matches \\
UCI air-quality CO & periodic & periodic & 24.00 & 23.58 & Matches \\
NYC 311 ticket resolution & periodic & periodic & 24.00 & 24.03 &
Matches \\
Japan arrivals & periodic & periodic & 4.00 & 4.00 & Matches \\
GOOG daily close & stochastic persistence & stochastic persistence & ---
& --- & Matches \\
Hyndsight page views & periodic & periodic & 7.00 & 7.02 & Matches \\
sunspot monthly area & periodic & periodic & 132.00 & 131.46 &
Matches \\
U.S. consumption & stationary irregular & stationary irregular & --- &
--- & Matches \\
\bottomrule
\end{tabularx}
\end{table}
\endgroup

Coffee and GOOG prices illustrate the stop case. Both can yield visually
smooth low-frequency components, but process assessment identifies
stochastic persistence and withholds deterministic reconstruction.

\subsection{Active-regime
qualifications}\label{active-regime-qualifications}

Applying level-based change-point analysis with the package defaults revealed
change points in some series. When the final regime was too short, the active
scope was selected with the default 30-observation half-life look-back.
The analytical scope selected for analysis---full series or active regime---can change
the process assessment outcome. Table~\ref{tab:active-scope-comparison}
summarizes the four full-to-active scope comparisons.

\begin{table}[htbp]
\centering
\caption{Comparison of full-series and active-scope process results.}
\label{tab:active-scope-comparison}
\small
\begin{tabular}{p{0.28\linewidth}p{0.28\linewidth}p{0.28\linewidth}}
\toprule
Series & Full series & Active regime \\
\midrule
Monthly car sales & Periodic & Stationary-irregular \\
U.S. consumption & Stationary-irregular & Stochastic persistence \\
Biomass power & Deterministic trend & Stochastic persistence \\
Sunspot area & Periodic & Stochastic persistence \\
\bottomrule
\end{tabular}
\end{table}

For monthly car sales, the full series supported periods of 12 and 6
observations, but the active regime was stationary-irregular (the series has no
supported trend or periodic component and is not persistent) and provided no
verified active period.

For U.S. consumption, the full series was stationary-irregular, while the
shorter active regime was persistent.

For biomass power, the full series showed a deterministic trend, but the active
regime showed stochastic persistence.

For sunspot area, the full series was periodic, while the shorter active regime
was persistent.

The level-based change-point screen identified variance change points in UCI
air-quality CO (9), NYC 311 resolution (10), and Hyndsight page views (4). For
monthly series, an active segment shorter than 60 observations may remain
unverified for annual structure even when a full-history period is supported.

In the NYC 311 result, the active scope retained verified daily structure and
allocated 80.37\% of full-series observed variance to reconstructed trend and
seasonal components, with 19.63\% residual variance and a residual DW of
2.3798. Coffee and GOOG remained stopped in both scopes because their behaviour
was persistent.

\subsection{Comparison with other decomposition
methods}\label{comparison-with-other-decomposition-methods}

This comparison examines explained variance for SSA and conventional seasonal
decomposition under the documented configurations. STL and MSTL were supplied with documented seasonal periods and
used default \pkg{Statsmodels} settings. In contrast, \pkg{tseda} first
assessed the signal, inferred candidate structure through SSA, and
reconstructed only accepted signal groups. Thus, the comparison is not a
reconstruction comparison: it evaluates reconstruction after
\pkg{tseda}'s screening against methods whose seasonal periods were supplied
in advance. The results show that SSA-based reconstruction can be broadly
comparable to STL and MSTL on this variance measure, although the relative
differences vary by dataset. All methods used
\(100[1 - \text{RSS}/\text{TSS}]\), computed on the SSA-preprocessed
observed series over the full-series scope. TSS is
centred and RSS is residual sum of squares.
Table~\ref{tab:cross-method-variance} reports the full-series explained and
unexplained variance for the three methods.

\begin{table}[tbp]
\centering
\setlength{\tabcolsep}{4pt}
\caption{Full-series explained and unexplained variance (percent) for SSA, default STL, and default MSTL. \(\Delta\text{ STL}\) and \(\Delta\text{ MSTL}\) report absolute percentage-point differences \(|\text{SSA}-\text{STL}|\) and \(|\text{SSA}-\text{MSTL}|\).}
\label{tab:cross-method-variance}
\tiny
\setlength{\tabcolsep}{2pt}
\begin{tabular}{>{\raggedright\arraybackslash}p{0.18\textwidth}>{\centering\arraybackslash}p{0.125\textwidth}>{\centering\arraybackslash}p{0.125\textwidth}>{\centering\arraybackslash}p{0.125\textwidth}>{\centering\arraybackslash}p{0.095\textwidth}>{\centering\arraybackslash}p{0.095\textwidth}}
\toprule
Dataset & SSA & STL & MSTL & $\Delta$ STL & $\Delta$ MSTL \\
\midrule
monthly car sales & 97.28 / 2.72 & 96.54 / 3.46 & 95.46 / 4.54 & 0.74 & 1.82 \\
UCI air-quality CO & 74.82 / 25.18 & 81.68 / 18.32 & 75.52 / 24.48 & 6.86 & 0.70 \\
Japan arrivals & 97.29 / 2.71 & 99.06 / 0.94 & 99.18 / 0.82 & 1.77 & 1.89 \\
Hyndsight page views & 85.89 / 14.11 & 90.07 / 9.93 & 88.52 / 11.48 & 4.18 & 2.63 \\
sunspot monthly area & 73.42 / 26.58 & 74.65 / 25.35 & 65.80 / 34.20 & 1.23 & 7.62 \\
NYC 311 ticket resolution & 80.37 / 19.63 & 74.42 / 25.58 & 68.23 / 31.77 & 5.95 & 12.14 \\
\textbf{Mean} & \textbf{84.85 / 15.15} & \textbf{86.07 / 13.93} & \textbf{82.12 / 17.88} & --- & --- \\
\bottomrule
\end{tabular}
\end{table}

This descriptive comparison shows that SSA can provide useful reconstructions
under the declared process. Explained variance is a reconstruction metric for
these conditional configurations, with SSA first applying the workflow's process
assessment and STL and MSTL receiving supplied seasonal periods. Out-of-sample
forecasting accuracy, such as RMSE or MASE, is outside this comparison because
\pkg{tseda} evaluates pre-modelling structural suitability rather than predictive
estimation.

\section{Discussion and limitations}\label{discussion-and-limitations}

\subsection{Analytical contribution}\label{analytical-contribution}

This work proposes a reproducible exploratory assessment methodology for
determining whether further structural characterization is supported before
decomposition or modelling is attempted.
Singular spectrum analysis provides the spectral characteristics used to organize
and represent the observed signal. The workflow combines these characteristics
with persistence and noise diagnostics, including statistical tests for
stochastic persistence, to separate organized structure from noise- and
persistence-dominated behaviour.

The proposed procedure was evaluated through controlled simulation studies and
then applied to 10 curated real-world datasets. The simulation results show that
structure recognition is the workflow's strongest operating task: 94.30\% of
structure cases were routed to structure in held-out evaluation. The benchmark
results provide an additional check across 10 curated series. Discrimination
between noise and stochastic persistence is less accurate and is not the primary
contribution of the current workflow. The central contribution is therefore a
reproducible pre-modelling assessment that identifies supported deterministic
structure and reduces unsupported decomposition.

The workflow identifies deterministic structure with minimal configuration.
It combines spectral characteristics of SSA with established time-series
procedures for persistence, noise, periodicity, residual, and scope assessment.
The user does not need to specify a decomposition period or establish a smooth
component before the first-pass assessment. Default settings provide an initial
working result; the analyst can then review, calibrate, or revise the settings
when the evidence warrants it.

Time-series analysis is commonly understood through visual inspection. For this
reason, \texttt{tseda} presents the result through incrementally developed plots:
one plot displays process and suitability evidence, another displays the selected
window and spectral structure, and later plots show candidate components,
periodic verification, residual behaviour, and active-scope comparison. Numerical
diagnostics support these views within the analyst's visual and domain judgment.

The initial \texttt{structure} route may lead to a \texttt{proceed} analytical
action when subsequent evidence supports further smooth, generalized additive,
or seasonal modelling. It may instead lead to \texttt{qualify}. The initial
\texttt{noise} and \texttt{persistence} routes ordinarily lead to a
\texttt{stop} analytical action and direct attention toward stochastic,
differenced, or autoregressive methods. Regime boundaries can also inform the context window used downstream.

\subsection{Regime awareness and the scope of change-point analysis}

Change-point analysis is closely connected to time-series analysis because
changes in level, trend, seasonality, or residual variance can alter the
modelling evidence obtained from the same series. Operational systems can change
for reasons of process, policy, sensors, or demand; consequently, an operational
workflow needs to retain and interpret regime boundaries. The relevant question
depends on the analyst's intent. The analyst can decide to analyze the full series, a component identified by
the analysis, or a segment of the series based on historical evidence and
analytical goals. These choices determine whether the analysis examines overall,
trend, seasonal, residual, or recent behaviour.

\texttt{tseda} uses PELT for change-point screening, following the established
method described by Killick and the implementation developed by Truong
\citep{killick2012pelt,truong2020ruptures}. It surfaces candidate boundaries
for the raw series or its components and retains them alongside full-history
and active-scope evidence.

For a given analytical goal, change-point analysis involves several analytical
choices. A complete evaluation of change-point penalty scaling, active-regime
look-back, and component-specific applications is outside the scope of this paper. The
primary synthetic routing matrix therefore excludes change-point outcomes, as
introduced in Section~4. This separation keeps process-routing performance
distinct from segmentation choices that depend on the analyst's objective.
Practitioners can tune PELT penalties and active-scope settings for a specific
workload using the paired, predeclared calibration protocol demonstrated in
Section~\ref{threshold-sensitivity-analysis}. That section examines $\tau$; the
same protocol can be applied to PELT penalties or active-regime look-back.

\subsection{Empirical findings and operating boundaries}

The empirical findings are most useful when organized as practical decisions:

\begin{enumerate}
\item Structure recognition is the workflow's strongest operating task. The
practical decision rule is to proceed or qualify structure for downstream
assessment, then inspect trend, period, reconstruction, residual, and scope
evidence; the full held-out accuracy and precision figures are reported in
Section~4.4.

\item Noise and persistence routes carry weaker and less symmetric screening
performance than structure recognition. These routes direct the analyst toward
stochastic, differenced, or autoregressive methods, while structure results
remain conditional on downstream support.

\item The workflow can be calibrated for a representative workload with labeled
historical data and a declared acceptance rule. Section~\ref{threshold-sensitivity-analysis}
demonstrates the paired protocol for the window-refinement threshold $\tau$;
analysts should repeat it with representative cases and application-specific
acceptance criteria.

\item The configuration is open and the effective settings are retained in each
evidence record. If behaviour differs from an application requirement, the analyst
should identify the governing parameter, inspect the implementation, and perform
sensitivity analysis. When threshold adjustments alone do not satisfy domain
constraints, analysts can modify or extend the underlying diagnostic rules
directly through the open configuration.

\item The staged interface gives the analyst evidence at successive points in
the workflow. Initial ACF and PACF plots and process-assessment diagnostics
support persistence review; supported structure then exposes window, component,
periodicity, reconstruction, residual, and active-scope evidence for further
analysis.
\end{enumerate}

On the 10-series real-world benchmark, one-pass execution matched all 10
prespecified full-series analytical references and recovered all 6 documented
periods within 15\%. These outcomes evaluate declared benchmark expectations;
component meaning and process-level classification remain matters for domain
validation. In the full-series variance comparison, SSA reconstructions
achieved a mean explained variance of 84.85\%, broadly comparable to STL
(86.07\%) and MSTL (82.12\%) although STL and MSTL were supplied with known
seasonal periods. These real-world results provide an operating check across
structurally varied datasets.

\subsection{Limitations}

Several practical boundaries remain:
\begin{itemize}
\item The simulation matrix evaluates full-series routing over specified
univariate data-generating processes. Short terminal regimes, variance-shift edge cases, and
multivariate or irregularly sampled series fall outside the current scope.
\item Default thresholds retain the operating-choice interpretation from
Section~2.2; applications with strict false-positive budgets should perform local
sensitivity calibration on representative data.
\item For monthly series, active regimes shorter than 60 observations may lack
sufficient cycle support to verify annual periodicity, even when full-history
structure is clear.
\item \texttt{tseda} provides operational evidence for human review of process
routing, reconstruction, and scope. Component meaning and forecasting outcomes
require domain and validation evidence outside the assessment workflow.
\end{itemize}

\section{Conclusion}\label{conclusion}

\texttt{tseda} provides a reproducible exploratory assessment methodology for
regularly sampled univariate time series. It separates analytical scope selection, two-stage
process routing, component grouping, and residual diagnostics. The workflow
helps an analyst determine whether deterministic structure is supported before
fitting smooth or seasonal models.

Across 25,500 synthetic series and 10 curated real-world datasets, the workflow
identified organized periodic and trend signals, separated them from diffuse
noise and stochastic persistence, retained scope-dependent full-history and
active-regime evidence, and produced reconstructions broadly comparable to STL
and MSTL under the documented configurations. Each run preserves its configuration,
diagnostics, and \texttt{proceed}, \texttt{stop}, or \texttt{qualify} decision
in a structured evidence record. This gives practitioners an auditable
foundation for model selection and domain interpretation.

A package sensitivity-analysis API that applies parameter sweeps, records paired
results, and reports effective configuration, reconstruction, and residual
metrics would be a useful future feature.

\appendix

\section{Algorithm and diagnostic glossary}\label{algorithm-and-diagnostic-glossary}

This glossary summarizes the principal methods and terms used in
\pkg{tseda}. It complements, rather than replaces, the definitions and
caveats given in the main text.

\begin{description}
\item[Singular spectrum analysis (SSA).] A decomposition method that
embeds a time series into overlapping lagged observations, separates
ranked matrix components, groups related components, and averages the
reconstructed matrices back into time-series components.

\item[Trajectory matrix.] The lagged-observation matrix used by SSA.
For window length \(L\), it contains \(L\)-element segments of the series;
each successive segment is shifted by one observation. A time series with
\(N\) observations produces \(K=N-L+1\) lagged segments.

\item[Rank.] The number of independent component directions needed to
represent a structure. In the manuscript, a trend of rank 1--2 or a pair
of rank 2 describes the approximate number of SSA components associated
with that structure.

\item[Eigenvalue.] A scalar measuring how much variation one SSA
component contributes to the trajectory matrix. Larger eigenvalues
represent larger shares of matrix variation. The eigenspectrum is the
ordered collection of these values.

\item[Eigenpair.] An eigenvalue together with its associated eigenvector,
or empirical orthogonal function (EOF). Eigenpairs are the elementary
building blocks of SSA. Two adjacent eigenvectors with similar
magnitudes and a phase-like pattern may form an oscillatory pair.

\item[EOF.] An empirical orthogonal function: a pattern associated with an
SSA eigenpair. It describes how a component varies across the lagged
coordinates of the trajectory matrix.

\item[Diagonal averaging.] The SSA operation that converts a reconstructed
component matrix back into an ordinary time series by averaging values on
its anti-diagonals.

\item[Cadence-based SSA window initialization.] \pkg{tseda} initializes the
SSA window from the sampling cadence and applies a bounded trailing-eigenvalue
check as a limited refinement heuristic. Because the trailing eigenvalue is the
smallest retained eigenvalue, its share is bounded above by \(1/L\); with the
default threshold, the check cannot discriminate spectral shape once \(L>10\).
The selected window is an initialization choice, not an estimated optimum.

\item[Kneedle-style elbow.] A rule that finds the point in a normalized
eigenvalue curve that deviates farthest from the straight line joining
its endpoints. It separates a candidate signal pool from the flatter
residual pool.

\item[Variance-threshold grouping.] An alternative component-grouping
mode that selects the smallest leading component pool whose eigenvalues
reach a configured fraction of total spectral variance.

\item[FFT.] The fast Fourier transform, a numerical method for computing
the frequency content of a time series. In periodicity verification,
\pkg{tseda} uses it to calculate the dominant frequency of a detrended
SSA pair and converts that frequency into a period.

\item[Monte Carlo AR(1) screen.] A candidate-period reference test that
fits a stationary first-order autoregressive process to the detrended
series, generates fitted surrogate series, and compares their
candidate-frequency strength with the observed strength. The comparison is
conditional on the candidate selected from the observed series and does not
repeat the complete candidate-selection procedure. It is therefore not a
multiple-search-adjusted significance test or proof of deterministic periodicity.

\item[Red-noise null.] A fitted persistent-noise reference in which
adjacent values are correlated according to an AR(1) model. It is used
as a comparison for possible periodic peaks, not as a model of every
dependent or random-walk process.

\item[PELT.] Pruned Exact Linear Time, a dynamic-programming change-point
algorithm implemented here through \pkg{ruptures}. PELT seeks a
piecewise-constant segmentation and penalizes each additional boundary.
In \pkg{tseda}, the level cost and optional distributional cost are used
for regime and residual variance review.

\item[RBF cost.] A radial-basis-function cost that compares segment
distributions rather than only mean level. It is an optional PELT cost
for complex or shorter segments.

\item[STL.] Seasonal-trend decomposition using LOESS, a method that
iteratively separates trend and a fixed seasonal component using local
polynomial smoothing.

\item[MSTL.] Multiple seasonal-trend decomposition using LOESS, an STL
extension that estimates multiple seasonal periods together with trend.

\item[Durbin--Watson statistic.] A residual diagnostic comparing adjacent
residual differences with residual squared magnitude. Values near 2
indicate little first-order serial correlation; the configured
1.5--2.5 interval is an exploratory screening band, not a formal test
of residual independence.

\item[ACF and PACF.] The autocorrelation function (ACF) summarizes
correlation between a series and its earlier lags. The partial
autocorrelation function (PACF) summarizes the additional correlation at
each lag after intervening lags are accounted for.
\end{description}

\section{Mathematical specification of process assessment criteria}\label{app:process-specification}

This appendix reproduces the implemented default process-assessment rules in
\pkg{tseda} 5.2. It is descriptive: the code may accept a configuration override,
and reported results refer to the effective configuration retained by the evidence
record.

\subsection{Spectrum and test conventions}

For a selected window \(L\), \pkg{tseda} decomposes the level series by SSA and
computes eigenvalues \(\lambda_1\geq\cdots\geq\lambda_L\). The eigenvalue ratios
are
\[
r_j=\frac{\lambda_j}{\sum_{i=1}^{L}\lambda_i}, \qquad
q_k=\sum_{j=1}^{k}r_j,
\]
where the implementation uses \(k=\min(5,L)\) for the Stage 1 and Stage 2 top-k
concentration values. Let \(u_1=(u_{1,1},\dots,u_{L,1})^\top\) denote the
first left singular vector (EOF). For a length-\(L\) EOF vector, the implemented smoothness measure is
\[
s=\frac{1}{L-1}\sum_{i=1}^{L-1}|u_{i+1,1}-u_{i,1}|.
\]

For the second spectrum, \(y_t'=y_t-y_{t-1}\) and \(L'=\min(L,\lfloor n'/2\rfloor)
\), with \(n'=n-1\). The differenced top-one and top-k shares are
\(r'_1\) and \(q'_k=\sum_{j=1}^{k}r'_j\). The implemented persistence rule uses
\[
c'=\min(r'_1,q'_k)
\]
when both differenced shares are available.

The level and differenced ADF tests use
\[
\mathrm{ADF}(y_t,\text{constant}),
\qquad
\mathrm{ADF}(\Delta y_t,\text{constant}),
\]
with automatic lag selection and
a Schwert-style maximum lag
\[
M=\operatorname{round}\left(12(n/100)^{1/4}\right).
\]
The level KPSS test uses constant regression and automatic lag selection.
Undefined or numerically invalid test results are treated as unavailable.

\subsection{Stage 1: diffuse-noise screen}

Stage 1 treats the level-series spectrum as diffuse when at least five of the
following seven checks pass:
\[
\begin{aligned}
r_1 &\leq 0.30, & \text{low leading concentration},\\
s &\geq 0.05, & \text{rough leading EOF},\\
|\rho_1| &\leq 0.40, & \text{low lag-one correlation},\\
R^2_{\mathrm{lin}} &\leq 0.20, & \text{weak linear trend},\\
p_{\mathrm{ADF},y}&\leq 0.05, & \text{level stationary},\\
p_{\mathrm{ADF},\Delta y}&\leq 0.05, & \text{difference stationary},\\
p_{\mathrm{KPSS},y}&>0.05, & \text{level not persistent}.
\end{aligned}
\]
Here \(\rho_1\) is the Pearson lag-one autocorrelation, and \(R^2_{\mathrm{lin}}\)
is the coefficient of determination from ordinary least-squares fitting against
observation index. The default evidence count is five of seven.

Diffuse-noise support is vetoed when any of the following hold:
\[
\begin{aligned}
&p_{\mathrm{ADF},y}>0.05 \text{ and } p_{\mathrm{ADF},\Delta y}\leq0.05,
&&\text{unit-root-like persistence evidence},\\
&|\rho_1|\geq0.50,
&&\text{high lag-one persistence},\\
&S_{\mathrm{peak}}\geq0.30,
&&\text{strong dominant periodic organization},\\
&\max(v_f/v_s,v_s/v_f)\geq2.25,
&&\text{half-split variance shift},
\end{aligned}
\]
where \(S_{\mathrm{peak}}\) is the normalized FFT strength of the dominant valid
candidate period, and \(v_f,v_s\) are variances of the first and second halves.
If the vetoed diffuse hypothesis passes, the route is \code{noise}; otherwise the
organized spectrum advances to Stage 2.

\subsection{Stage 2: six-point persistence screen}

Stage 2 increments \(P\) by one for each of the following six conditions:
\[
\begin{aligned}
P_1:&\quad r_1\geq0.50,\\
P_2:&\quad \beta<-1.5,\quad |\beta-(-2.0)|\leq1.0,
\quad R^2_{\log}\geq0.90,\\
P_3:&\quad s\leq0.02,\\
P_4:&\quad c'\leq0.55,\\
P_5:&\quad p_{\mathrm{ADF},y}>0.05
\text{ and }p_{\mathrm{ADF},\Delta y}\leq0.05,\\
P_6:&\quad p_{\mathrm{KPSS},y}\leq0.05.
\end{aligned}
\]
Here \(\beta\) and \(R^2_{\log}\) are the slope and fit coefficient from regressing
\(\log\lambda_j\) on \(\log j\). The exact implemented tail ranks are
\[
\begin{aligned}
t_0 &= \min\!\left(\max(2,\operatorname{round}(0.05L)),L-2\right),\\
t_1 &= \min\!\left(\max(t_0+2,\lfloor0.75L\rfloor),L\right).
\end{aligned}
\]
The regression uses ranks \(j=t_0+1,\ldots,t_1\) only when
\(t_1-t_0\geq2\).

Persistence is affirmative if
\[
P=\sum_{m=1}^{6}P_m\geq5
\]
or by the stationary high-persistence override
\[
\rho_1\geq0.55\quad\text{and}\quad c'\leq0.55.
\]
The default override threshold is therefore the same 0.55 lag-one cutoff and
0.55 differenced-concentration cutoff used in the code. The implementation also
uses a persistence rescue if a supported persistence pattern has trend
\(R^2\geq0.60\) and trend-form ADF evidence rejects a unit root. A mixed
trend-plus-periodicity route additionally requires trend \(R^2\geq0.50\).
These downstream rescue rules do not replace the two persistence gates above.

\section*{Statements and Declarations}

\textbf{Funding}: The author did not receive support from any organization for the submitted work.

\textbf{Competing Interests}: The author has no competing interests to declare that are relevant to the content of this article.

\textbf{Author Contributions}: Rajiv Sambasivan is the sole author and performed all conceptualization, methodology, software development, validation, and manuscript preparation.

\textbf{Data Availability}: The author confirms that the data supporting the findings of this study are
available within the article and its supplementary materials. The submission
materials include the synthetic-study raw outputs and summaries, locally
retained benchmark artifacts and results, package source metadata, dataset
provenance, environment records, reproduction commands, and checksums
required to reproduce the reported analyses. The publication reproducibility
bundle is in \texttt{tseda\_pub\_dev} \citep{tseda_pub_dev2026}. For benchmark series whose
original source cannot be recovered, the corresponding local benchmark artifact
is identified as the evaluation input.

\begin{sloppypar}
\textbf{Code Availability}: The \texttt{tseda} 5.2 source code, tests, benchmark scripts,
and reproducibility runners are openly available under the MIT License at
\url{https://github.com/rajivsam/tseda} (commit
\(\texttt{545f24fa8b7b577d577a30ce29e4c2226aa1a546}\)). The manuscript,
\texttt{Makefile}, evidence results, real-world inputs, and submission bundle
are retained at \url{https://github.com/rajivsam/tseda_pub_dev}, tagged
\texttt{v1.0.2-submission} at commit
\(\texttt{3bf2ed23d92d0b5083cdccc7c535c24102b38614}\).
\end{sloppypar}

\ifdefined\ARXIVBUILD
  \bibliographystyle{elsarticle-harv}
  \bibliography{references}
\else
  \bibliographystyle{elsarticle-harv}
  \bibliography{references}
\fi
\end{document}